%% file: main.tex
\pdfoutput=1
\documentclass[letterpaper]{article} 

\newif\ifanonymous
\anonymousfalse 

\ifanonymous
  \usepackage[submission]{aaai2027} 
\else
  \usepackage{aaai2027} 
\fi

\usepackage[hyphens]{url}
\usepackage{graphicx}
\usepackage{natbib}
\usepackage{caption}
\usepackage[utf8]{inputenc}
\usepackage{booktabs}
\usepackage{amsfonts}
\usepackage{nicefrac}
\usepackage{microtype}
\usepackage{amsmath}
\usepackage{amssymb}
\usepackage{array}
\usepackage[capitalize]{cleveref}

\newcommand{\jh}[1]{{\color{black}{#1}}}

\usepackage{comment}

\ifanonymous
  \title{DRUM: Dense Reliability Utilization Module for Robust Autonomous Driving Perception}
  \author{Anonymous Submission}
  \affiliations{}
\else
  \title{DRUM: Dense Reliability Utilization Module\\
  for Robust Autonomous Driving Perception}
  \author{
    Junhyung Kim\textsuperscript{\rm 1},
    Mingu Kang\textsuperscript{\rm 2},
    YunSeok Choi\textsuperscript{\rm 1}\thanks{Corresponding author.}
  }
  \affiliations{
    \textsuperscript{\rm 1}Sungkyunkwan University\\
    \textsuperscript{\rm 2}Seoul National University\\
    \{at100, ys.choi\}@skku.edu, gms5560@snu.ac.kr
  }
\fi

\begin{document}

\maketitle
\input{sections/0_abstract}
\ifanonymous
\else
  \begin{links}
    \link{Project Page}{https://bellissimo-ai.github.io/DRUM-page/}
  \end{links}
\fi
\input{sections/1_introduction}
\input{sections/2_related}
\input{sections/3_method}
\input{sections/4_experiments}
\input{sections/5_conclusion}
\input{sections/Acknowledgements}

\FloatBarrier

\input{references-paper.tex}
\onecolumn
\begingroup
\let\cite\citep
\input{supplement}

\medskip
\renewcommand{\bibfont}{\small}
\setlength{\bibhang}{1em}
\setlength{\bibsep}{3pt}

\input{references-supplement.tex}
\clearpage
\endgroup

\end{document}

%% file: sections/0_abstract.tex
\begin{abstract}
Robust autonomous driving perception requires effective LiDAR-camera fusion to understand complex driving scenes. However, existing Bird's-Eye View (BEV) fusion methods often combine modalities without considering the region-dependent reliability of each sensor. 
This design limits robustness against camera and LiDAR degradation caused by occlusion, visual corruption, adverse weather, and long-range sparsity. To overcome this limitation, we propose \textbf{DRUM (Dense Reliability Utilization Module)}, a reliability-aware BEV fusion framework that \jh{modulates each modality according to how informative it is in different parts of a scene}.
Rather than using a fixed fusion rule, DRUM \jh{learns a spatially varying gating signal from camera and LiDAR features that responds to local sensor degradation, strengthening informative regions and suppressing degraded observations}. This enables the fused representation to adapt to local sensor quality. DRUM achieves state-of-the-art performance on aiMotive across diverse scenarios, controlled corner cases, and long-range detection, and further generalizes to nuScenes with competitive accuracy while maintaining efficient fusion-module overhead. \jh{Controlled degradation experiments further show that the learned gates respond selectively to the degraded modality.}
\end{abstract}

%% file: sections/1_introduction.tex
\section{Introduction}

Autonomous driving systems require a comprehensive understanding of complex environments to ensure safe and reliable decision-making \cite{geiger2012we}. Among various perception components, accurate 3D object detection is particularly critical, as it provides precise spatial information about surrounding objects for downstream planning and control. While early approaches often relied on single-modality inputs, such as LiDAR-based representations \cite{lang2019pointpillars, zhou2018voxelnet}, recent advances have focused on multimodal fusion to exploit complementary sensor characteristics, such as LiDAR's precise geometry and cameras' rich semantics \cite{liang2022bevfusion, liu2023bevfusion}. However, robust multimodal fusion requires more than simply combining complementary features; \jh{it also requires accounting for how the informativeness of each modality varies across the Bird's-Eye View (BEV) space.}

Early multimodal 3D object detection methods combined heterogeneous sensor data through geometric alignment or sequential fusion strategies \cite{chen2017multi, ku2018joint, vora2020pointpainting}. More recent fusion frameworks have improved multimodal 3D perception through unified BEV representations, transformer-based interactions, and adaptive fusion strategies \cite{liang2022bevfusion, liu2023bevfusion, yan2023cross, li2024gafusion, fayyad2020deep}. However, \jh{many of these methods do not account for how reliable camera and LiDAR features are at individual BEV locations.} This becomes problematic in real driving environments, where sensor reliability varies across regions. For example, camera features may be unreliable in regions affected by glare, occlusion, or poor illumination, while LiDAR features may become sparse or noisy in distant, heavily occluded, or adverse-weather regions \cite{mirza2021robustness, hwang2022cramnet}. If such locally degraded features are fused using fixed or globally shared weights, unreliable signals can be propagated into the fused BEV representation and surface as detection failures in the affected regions, such as mislocalized boxes, duplicate or background false positives, and missed objects.

Uncertainty quantification (UQ) provides a principled framework for modeling predictive confidence, often by distinguishing epistemic, aleatoric, and distributional sources of uncertainty \cite{malinin2018predictive}. Bayesian and ensemble-based approaches, such as stochastic regularization and deep ensembles, provide reliable uncertainty estimates \cite{lakshminarayanan2017simple, gal2016dropout}, but often require substantial computational overhead \cite{dusenberry2020efficient, jia2020efficient}, limiting their applicability in real-time autonomous driving systems. Alternative approaches, including conformal prediction, evidential methods, and deterministic UQ, offer efficient or complementary alternatives \cite{angelopoulos2023conformal, charpentier2020posterior, franchi2022latent, mi2022training, ni2023brain, chen2025hyperdimensional}, but they mainly focus on prediction-level or unimodal uncertainty and are not primarily designed to guide spatially structured multimodal BEV fusion.

Recent multimodal fusion methods have begun to incorporate reliability information into the fusion process \cite{han2022multimodal, li2024gafusion, palladin2024samfusion}. Nevertheless, their reliability estimates are often coarse, globally shared, competitive across modalities, or tightly coupled with specific fusion modules. These designs can be effective in many settings, but such reliability assumptions may break down when reliability varies across BEV locations within a scene, or when camera and LiDAR are simultaneously degraded in different regions. \jh{This motivates our approach: rather than fixing the fusion rule in advance, we let the network learn, from the modality features themselves, a spatially varying signal that reflects local sensor degradation and use it to modulate features before fusion.
We treat this signal as a proxy for modality reliability: learned end-to-end through the detection objective without supervision on sensor quality, it is not a calibrated uncertainty score, and we instead verify empirically that it responds to degradation in the expected direction. A probabilistic interpretation is provided in the Technical Supplement.}

To this end, we propose \textbf{DRUM (Dense Reliability Utilization Module)}, a region-level reliability-aware fusion framework for robust multimodal BEV perception. DRUM decomposes the BEV space into latent reliability regions to capture structured degradation patterns, \jh{aggregates modality-specific evidence within each region, and infers a separate region-level gate for each modality. These region-level gates} are then projected back into dense spatial reliability maps and used to modulate camera and LiDAR features before fusion. This region-to-dense formulation enables location-adaptive feature modulation, while the non-competitive design allows multiple modalities to be independently activated or suppressed when necessary. \jh{As a result, DRUM couples this signal directly with representation learning and yields spatial maps that show where each modality is favored.
By suppressing a degraded modality only where degradation occurs, DRUM reduces these failures: when part of the camera view is blurred, its AP in that region drops by 0.8 points versus 3.3 for BEVFusion.}

The main contributions of this work are as follows:
\begin{itemize}
\jh{\item We formulate reliability as a spatially varying gating signal learned from modality features alone, and verify empirically that it tracks controlled sensor degradation, including degradation confined to part of a scene.}

\jh{\item We propose \textbf{DRUM}, which decomposes the BEV space into latent reliability regions and applies non-competitive sigmoid gating so that both modalities can be suppressed at locations where neither is informative.}

\item We demonstrate that DRUM improves robustness across diverse driving scenarios, controlled corner cases, and long-range detection with lightweight computational overhead.
\end{itemize}

%% file: sections/2_related.tex
\section{Related Work}

\paragraph{Multimodal 3D Object Detection.}

3D object detection is a fundamental task for autonomous driving, where the goal is to estimate 3D bounding boxes and object orientations from sensor observations \cite{geiger2012we}. LiDAR-based methods model geometric structure with voxel- or pillar-based representations \cite{lang2019pointpillars, zhou2018voxelnet}, while the complementary semantics provided by cameras have motivated LiDAR-camera fusion for robust perception \cite{fayyad2020deep, yeong2021sensor}. Early fusion methods, including MV3D, AVOD, and PointPainting, rely on geometric alignment, sequential fusion, or semantic point augmentation \cite{chen2017multi, ku2018joint, vora2020pointpainting}. Later approaches improve cross-view alignment, point augmentation, virtual point generation, and voxel-level interaction \cite{sindagi2019mvx, yoo20203d, wang2021pointaugmenting, li2022unifying, yin2021multimodal}, but they are still largely driven by geometric or feature correspondence rather than explicit reliability estimation.

Recent methods have shifted toward BEV-space feature fusion by lifting image features into BEV through view transformation \cite{philion2020lift}. BEVFusion-based methods unify BEV representations \cite{liang2022bevfusion, liu2023bevfusion}, transformer-based methods enhance cross-modal interaction \cite{yan2023cross, wang2023unitr}, and GAFusion introduces guidance-based adaptive fusion \cite{li2024gafusion}. Nevertheless, most methods still treat fusion as feature aggregation, without explicitly modeling spatially varying reliability as a structured modulation signal.

\paragraph{Uncertainty Quantification.}

Uncertainty quantification (UQ) provides a framework for estimating predictive uncertainty, commonly distinguishing epistemic, aleatoric, and distributional forms of uncertainty \cite{malinin2018predictive}. Bayesian and ensemble-based methods, including Monte Carlo dropout and deep ensembles, provide effective uncertainty estimates \cite{lakshminarayanan2017simple, gal2016dropout}, but often introduce substantial computational overhead \cite{dusenberry2020efficient, jia2020efficient}. Deterministic UQ methods improve efficiency with single-pass uncertainty estimation \cite{franchi2022latent, mi2022training, ni2023brain, chen2025hyperdimensional}, although their practical reliability and calibration behavior remain active research topics \cite{postels2021practicality}. Representative directions include latent feature-based, sensitivity-based, and hyperdimensional prototype-based approaches.

Conformal prediction and evidential methods provide complementary perspectives on prediction reliability \cite{angelopoulos2023conformal, charpentier2020posterior}. However, most existing UQ approaches focus on prediction-level or unimodal uncertainty and are not designed to model spatially structured reliability for multimodal BEV feature fusion. In contrast, DRUM treats reliability as a spatially structured, feature-level control signal that is directly integrated into the fusion process.

\paragraph{Uncertainty-aware and Adaptive Sensor Fusion.}

Reliable sensor fusion is crucial in real-world degraded conditions, where modality quality varies due to occlusion, sparsity, adverse weather, sensor contamination, missing modalities, or sensor attacks \cite{mirza2021robustness, hwang2022cramnet, wang2024unibev, sun2020towards}. Prior works have improved robustness through additional sensors, adverse-condition fusion architectures, or feature-level fusion of intermediate sensor representations \cite{bijelic2020seeing, baumann2024cr3dt, broedermann2023hrfuser, liang2018deep}.

Recent adaptive fusion methods reweight modality contributions based on uncertainty estimates, feature informativeness, visibility cues, guidance signals, or hyperdimensional feature-level uncertainty representations \cite{han2022multimodal, palladin2024samfusion, li2024gafusion, chen2025hyperdimensional}. While effective, their reliability estimates are often coarse, globally shared, competitive across modalities, or tied to specific fusion modules. In contrast, DRUM models reliability with spatially structured latent regions and projects non-competitive region-level estimates into dense reliability maps, directly coupling reliability estimation with feature modulation.

%% file: sections/3_method.tex
\input{Figure/drum_architecture}

\section{Method}

We present \textbf{DRUM (Dense Reliability Utilization Module)}, a reliability-aware fusion framework for multimodal BEV perception, as illustrated in Figure~\ref{fig:drum_architecture}. In this work, we focus on LiDAR-camera BEV fusion, where the input modality features are camera BEV features $X^c$ and LiDAR BEV features $X^l$. For notational generality, we denote the modality features as $\{X^m\}_{m=1}^{M}$, with $M=2$ in our experiments. Given these BEV features, reliability-aware multimodal BEV fusion aims to produce a fused representation $X^f$ that preserves complementary information while suppressing unreliable features under localized sensor degradation. Each modality feature map is defined as $X^m \in \mathbb{R}^{C_m \times H \times W}$, where $C_m$ denotes the channel dimension of modality $m$ and $H \times W$ denotes the BEV spatial resolution. Formally, let $\mathcal{I}=\{1,\ldots,H W\}$ denote the set of BEV spatial locations. For each location $i \in \mathcal{I}$ and modality $m$, let $x_i^m \in \mathbb{R}^{C_m}$ denote the channel vector of $X^m$ at location $i$. DRUM estimates a dense channel-wise reliability map $G^m \in [0,1]^{C_m \times H \times W}$, whose vector at location $i$ is denoted by $g_i^m \in [0,1]^{C_m}$. This reliability vector controls the contribution of $x_i^m$ to the fused representation. Specifically, DRUM consists of Adaptive Region Assignment (ARA), Region-wise Feature Aggregation (RFA), and the Shared Gating Network (SGN) for dense channel-wise reliability estimation before fusion. The fused representation is then passed to a lightweight BEV network and a CenterPoint-style detection head.

\subsection{Adaptive Region Assignment (ARA)}
\label{method:ara}

ARA decomposes the BEV feature space into a set of $R$ latent regions to capture spatially varying characteristics such as occlusion, density variation, and sensor degradation. Rather than imposing predefined partitions, ARA learns a soft assignment that adapts to each scene, allowing the regions to align with underlying reliability structures. For efficiency, the assignment is computed on a downsampled BEV grid with stride $s_g$, while the final reliability maps are later upsampled to the original BEV resolution for feature modulation. In our implementation, we set $s_g=2$.

We first concatenate multimodal features as $X^{cat}=\mathrm{Concat}(X^1,X^2,\ldots,X^M)$, where $X^{cat}\in\mathbb{R}^{C_{\mathrm{cat}}\times H\times W}$ and $C_{\mathrm{cat}}=\sum_{m=1}^{M}C_m$, and obtain a low-resolution feature map $X^{cat}_{lr}$ by average pooling with stride $s_g$. We then project it into a shared embedding space as $Z=\phi(X^{cat}_{lr})$, where $Z \in \mathbb{R}^{D \times H' \times W'}$, $H'=H/s_g$, and $W'=W/s_g$. Let $\mathcal{J}=\{1,\ldots,H'W'\}$ denote the set of spatial locations on the downsampled grid, and let $z_j \in \mathbb{R}^{D}$ denote the embedding vector at location $j \in \mathcal{J}$. A set of learnable region queries $\{q_r\}_{r=1}^{R}$ with $q_r \in \mathbb{R}^{D}$ represents prototypical latent regions associated with different reliability patterns.

Each location $j \in \mathcal{J}$ is softly assigned to latent regions using the temperature-scaled cosine similarity $s_{j,r}=\langle \bar{z}_j,\bar{q}_r\rangle/\tau$, where $\bar{z}_j$ and $\bar{q}_r$ denote $\ell_2$-normalized embeddings and region queries, respectively. The temperature $\tau>0$ controls the sharpness of the soft assignment; a smaller $\tau$ produces more confident region assignments, while a larger $\tau$ yields smoother assignments. In our implementation, $\tau$ is fixed to $0.2$. The assignment weight is then computed by a softmax over the $R$ latent regions:
\begin{equation}
A_{j,r} = \frac{\exp(s_{j,r})}{\sum_{r'=1}^{R}\exp(s_{j,r'})}.
\end{equation}
This formulation induces a soft decomposition of the BEV space, where $A_{j,r}$ reflects the degree to which location $j$ belongs to a particular reliability region. As a result, the learned regions can serve as structured representations of spatial reliability rather than fixed geometric partitions.

To prevent degenerate solutions, we apply entropy and balance regularization. The entropy loss is defined as:
\begin{equation}
\mathcal{L}_{ent}
=
\left|
\mathbb{E}_{j}
\left[
-\sum_{r=1}^{R} A_{j,r}\log(A_{j,r}+\epsilon)
\right]
-
\alpha \log R
\right|,
\end{equation}
where $\alpha \in (0,1]$ controls the target entropy relative to the maximum entropy $\log R$, and $\epsilon$ is a small constant for numerical stability. In our implementation, $\alpha$ is set to $0.6$. The balance loss is defined using the region usage 
$\mu_r=\frac{1}{H'W'}\sum_{j \in \mathcal{J}} A_{j,r}$ as 
$\mathcal{L}_{bal}=\frac{\mathrm{Std}_r(\mu_r)}{\mathrm{Mean}_r(\mu_r)+\epsilon}$,
where $\mathrm{Std}_r(\cdot)$ and $\mathrm{Mean}_r(\cdot)$ denote the standard deviation and mean over regions, respectively. The entropy regularization prevents assignments from becoming either overly sharp or overly uniform, while the balance regularization encourages all latent regions to be utilized. Together, these regularizations help the learned soft partition capture heterogeneous reliability patterns in a stable and balanced manner.

\subsection{Region-wise Feature Aggregation (RFA)}
\label{method:rfa}

Given the latent reliability structure, RFA aggregates modality-specific features into region-level descriptors. The modality features are downsampled to the assignment-map resolution, denoted as $X^m_{lr} \in \mathbb{R}^{C_m \times H' \times W'}$, where $C_m$ is the channel dimension of modality $m$. For each region $r$, the assignment weights are normalized over spatial locations as $\tilde{A}_{j,r}=A_{j,r}/(\sum_{j' \in \mathcal{J}}A_{j',r}+\epsilon)$. For each modality $m$ and region $r$, the region-level descriptor is then computed as $F_r^m=\sum_{j \in \mathcal{J}} \tilde{A}_{j,r} x_{lr,j}^m$, where $x_{lr,j}^m \in \mathbb{R}^{C_m}$ denotes the channel vector of $X^m_{lr}$ at location $j$.

Here, $F_r^m \in \mathbb{R}^{C_m}$ is a modality-specific region descriptor. These descriptors summarize contextual evidence within each latent region, reflecting factors such as object layout, sparsity, and sensor degradation. Importantly, $F_r^m$ can be interpreted as modality-specific evidence conditioned on a shared reliability region, forming the basis for structured reliability inference.

\subsection{Shared Gating Network (SGN)}
\label{method:sgn}

SGN infers modality reliability from region-level descriptors using gate MLPs shared across latent regions. For each region $r$, we construct a region-level input by concatenating modality descriptors and the corresponding region query as $h_r=\mathrm{Concat}(F_r^1,F_r^2,\ldots,F_r^M,q_r)$. We then compute a modality-specific gating vector as $g_r^m=\sigma(\mathrm{MLP}_m(h_r))$, where $\sigma$ is the sigmoid function and $\mathrm{MLP}_m$ denotes the gate MLP for modality $m$, shared across all regions. Here, $g_r^m \in [0,1]^{C_m}$ denotes a channel-wise reliability vector for modality $m$ in region $r$.

Crucially, DRUM adopts a non-competitive gating formulation. Unlike softmax-based fusion, which enforces relative competition across modalities, this design allows multiple modalities to be simultaneously suppressed or activated. This is important for modeling real-world scenarios where all sensors may degrade concurrently. From a modeling perspective, this formulation treats reliability as an independent property of each modality rather than a relative score.

The region-level reliability vectors are projected to the spatial domain by mixing region gates with the soft assignment weights as $g_{lr,j}^m=\sum_{r=1}^{R}A_{j,r}g_r^m$, where $g_{lr,j}^m \in [0,1]^{C_m}$ denotes the channel-wise reliability vector at location $j$ on the gating grid. Equivalently, collecting all spatial locations gives the low-resolution reliability map $G_{lr}^m \in [0,1]^{C_m \times H' \times W'}$. We upsample it to the original BEV resolution as $G^m=\mathrm{Upsample}(G_{lr}^m)$, where $G^m \in [0,1]^{C_m \times H \times W}$. The vector of $G^m$ at original BEV location $i$ is used as the dense reliability vector $g_i^m$. These dense maps act as spatially resolved control signals that modulate modality features, providing both interpretability and adaptive fusion behavior.

The final fused representation is obtained as:
\begin{equation}
X^f = \psi\left(\sum_{m=1}^{M} T_m(X^m \odot G^m)\right).
\end{equation}
Here, $\odot$ denotes element-wise multiplication between the modality feature map and its channel-wise reliability map. $T_m(\cdot)$ is a modality-specific transformation layer that maps the gated modality feature map into a common output feature space, and $\psi(\cdot)$ is a fusion convolution after summing the transformed modality features. In our implementation, both $T_m$ and $\psi$ use $3 \times 3$ convolutions. Thus, reliability directly governs the contribution of each modality at every spatial location, integrating uncertainty-related reliability into representation learning.

\jh{
\subsection{Reliability Interpretation}
\label{method:reliability_interpretation}
The gates in Eq.~(3) are learned only through the detection objective, yet their role and parameterization support an interpretation as reliability signals.
Each gate multiplicatively modulates $X^m$ immediately before fusion and therefore cannot introduce new evidence; it only controls how much modality-specific information is propagated.
The gates are conditioned on region descriptors $F_r^m$, which summarize modality-specific evidence and reflect changes caused by sparsity, occlusion, glare, or poor illumination.
Moreover, the independent sigmoid formulation removes the unit-sum constraint of softmax-based weighting, so the gates can express how much each observation can be trusted on its own rather than only which modality is preferred.
The formulation therefore predicts an ordinal and selective response: degrading one modality should reduce its gate while leaving the gate of the unaffected modality intact.
We examine this behavior empirically in our experiments.
Accordingly, $G^m$ is interpreted as a spatially resolved reliability signal rather than a calibrated noise estimate or normalized precision ratio.
A probabilistic account of this formulation, based on precision-weighted fusion under a heteroscedastic observation model, is provided in the Technical Supplement.
}

\subsection{Training Objective}
\label{method:objective}

The overall objective is:
\begin{equation}
\mathcal{L} = \mathcal{L}_{task} + \lambda_{ent}\mathcal{L}_{ent} + \lambda_{bal}\mathcal{L}_{bal},
\end{equation}
where $\mathcal{L}_{task}$ denotes the task-specific detection loss produced by the downstream CenterPoint-style detection head. Following the CenterPoint-style formulation used in our detection head, this loss consists of a heatmap classification loss for object center prediction and regression losses for the corresponding 3D bounding box attributes.

The remaining terms regularize the latent reliability regions learned by ARA. Specifically, $\mathcal{L}_{ent}$ controls the sharpness of the soft region assignment by encouraging the assignment entropy to remain close to a target level, preventing overly sharp or overly uniform assignments. $\mathcal{L}_{bal}$ encourages balanced region usage so that the model does not concentrate most BEV locations into only a few latent regions. The coefficients $\lambda_{ent}$ and $\lambda_{bal}$ control the relative contributions of the entropy and balance regularization terms, respectively. Together, these losses enable DRUM to learn structured and balanced spatial reliability regions while preserving the primary detection objective.

%% file: Figure/drum_architecture.tex
\begin{figure*}[t]
\centering
\includegraphics[width=1.0\textwidth]{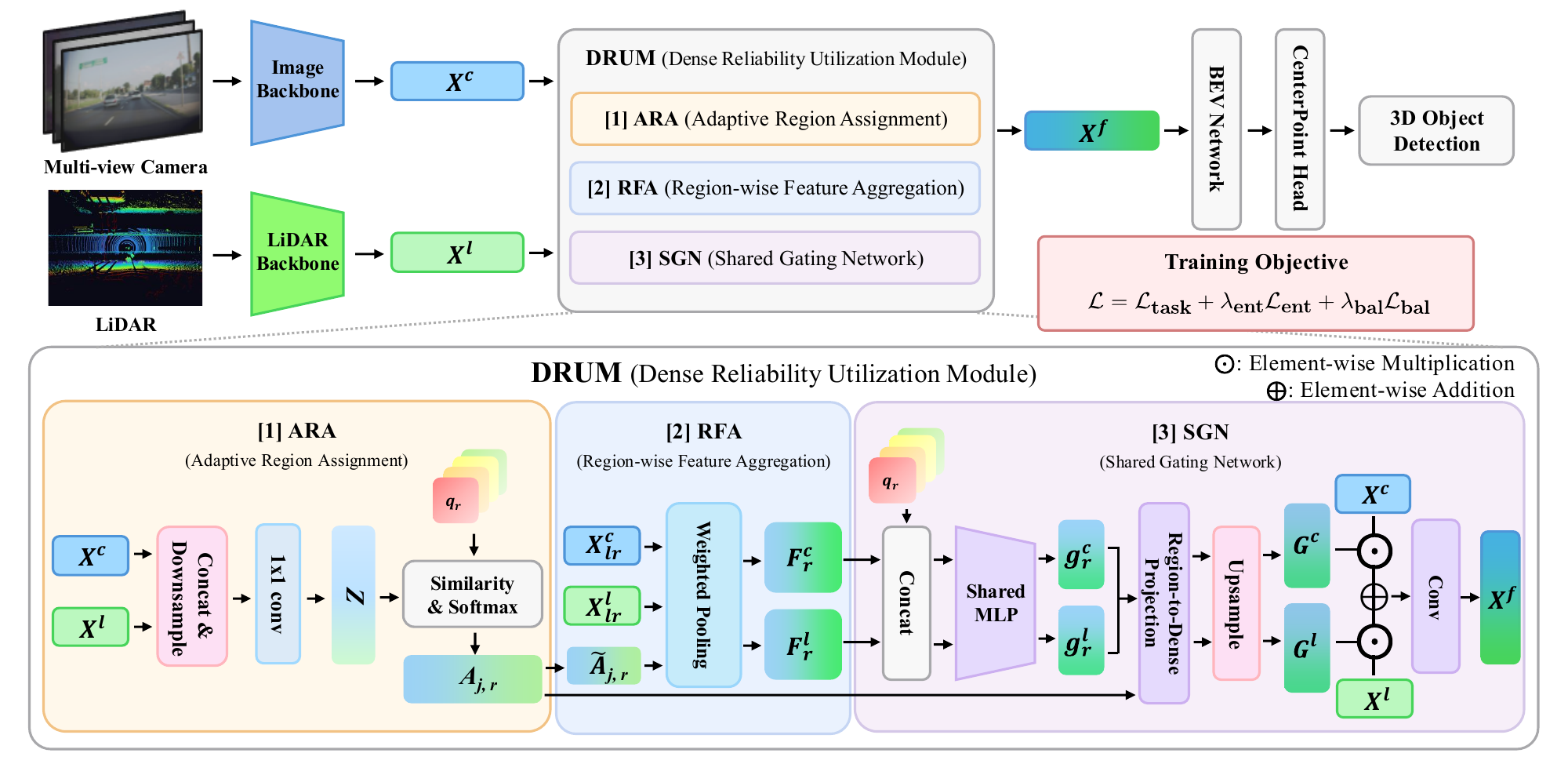}
\caption{
\textbf{Overall architecture of the proposed multimodal 3D object detection framework with DRUM.} Given camera and LiDAR BEV features, DRUM (Dense Reliability Utilization Module) \jh{infers a spatially varying gating signal for each modality.} ARA assigns each BEV location to latent reliability regions to capture spatial reliability patterns without predefined partitions. RFA aggregates modality-specific features within each region to obtain compact region-level evidence. SGN then predicts non-competitive reliability for each modality and projects it back to dense channel-wise reliability maps, which modulate the camera and LiDAR features before fusion. The fused BEV representation is further refined by a lightweight BEV network and passed to a CenterPoint-style detection head for 3D object detection.}
\label{fig:drum_architecture}
\vspace*{-0.3cm}
\end{figure*}

%% file: sections/4_experiments.tex
\section{Experiments}
\subsection{Experiment Setup}
\paragraph{Datasets and Evaluation Protocol.}
Since DRUM is designed to improve robustness when sensor reliability varies spatially, we use aiMotive~\cite{matuszka2022aimotive} as the primary benchmark for detailed evaluation. 
aiMotive includes highway, urban, night, and rain scenarios, and we additionally evaluate long-range detection beyond 75 meters, covering illumination changes, adverse weather, range-dependent sparsity, and occlusion. 
We further construct corner-case settings based on aiMotive, including Motion Blur (MB), Over-Exposure (OE), Under-Exposure (UE), and LiDAR-Fog (LF), to assess robustness under controlled sensor degradation, with details provided in the Technical Supplement. 
For aiMotive, we report Average Precision (AP) using both all-point and 11-point interpolation protocols for each scenario, along with the overall AP over predictions pooled across scenarios (the mean over corruption types for corner cases).

To examine whether DRUM generalizes beyond the primary robustness benchmark, we additionally evaluate it on nuScenes~\cite{caesar2020nuscenes}. 
For nuScenes, we follow the standard validation protocol and report mAP and NDS. 
In all tables, the best and second-best results are shown in bold and underlined, respectively. 
Implementation details, including the base architectures, insertion points, training settings, and baseline configurations for aiMotive and nuScenes, are provided in the Technical Supplement.

\jh{
\paragraph{Comparison Methods.}
On aiMotive, we compare DRUM with uncertainty-aware methods inserted at the same pre-fusion point of BEVFusion~\cite{matuszka2022aimotive}: InfMCD and InfNoise~\cite{mi2022training}, PostNet~\cite{charpentier2020posterior}, LDU~\cite{franchi2022latent}, and HyperDUM~\cite{chen2025hyperdimensional}.
On nuScenes, we report general LiDAR-camera fusion methods for context, including FUTR3D~\cite{chen2023futr3d}, MVP~\cite{yin2021multimodal}, AutoAlignV2~\cite{chen2022autoalign}, TransFusion~\cite{bai2022transfusion}, CMT~\cite{yan2023cross}, BEVFusion~\cite{liu2023bevfusion}, MSMDFusion~\cite{jiao2023msmdfusion}, DeepInteraction~\cite{yang2022deepinteraction}, SparseFusion~\cite{xie2023sparsefusion}, and GAFusion~\cite{li2024gafusion}, whose numbers are taken from their original papers under their respective training protocols.
We additionally evaluate PostNet, LDU, and HyperDUM on nuScenes, inserted at the same pre-fusion point and trained under the same protocol as DRUM, so that this group forms a controlled comparison.
Controlled comparisons with Cocoon~\cite{cho2025cocoon}, GAFusion, and a retrained BEVFusion are in the Technical Supplement.
}

\subsection{Experiment Results}
\paragraph{Main Results.}

\input{Table/aimotive_diverse}

Table~\ref{tab:aimotive_diverse} reports the results on aiMotive across diverse driving scenarios. 
DRUM achieves the best overall performance with 69.1 all-point AP and 67.6 11-point AP, outperforming the strongest baseline overall, HyperDUM, by 2.4 and 1.6 points, respectively. 
It also achieves the best results in highway, urban, and rain scenarios, with particularly notable gains in highway and rain, where sensor evidence can be affected by range-dependent sparsity and weather-induced degradation. 
Although HyperDUM performs best at night, DRUM remains competitive and delivers the strongest overall performance, suggesting that dense region-level reliability estimation can support more effective fusion under heterogeneous driving conditions.

\input{Table/aimotive_corner}

Table~\ref{tab:aimotive_corner} evaluates robustness under controlled sensor degradation, including Motion Blur (MB), Over-Exposure (OE), Under-Exposure (UE), and LiDAR-Fog (LF). 
DRUM achieves the best performance across all corner cases, obtaining 68.6 all-point AP and 67.3 11-point AP on average, improving over HyperDUM by 3.4 and 2.7 points, respectively. 
The consistent gains across both camera-side corruptions and LiDAR-side degradation suggest that DRUM does not simply rely on a single dominant modality, but adjusts modality contributions according to localized reliability.

\input{Table/aimotive_distant}

Table~\ref{tab:aimotive_distant} reports long-range detection results beyond 75 meters, where sparse LiDAR returns and reduced visual resolution make multimodal fusion more challenging. 
DRUM achieves the best overall performance with 52.2 all-point AP and 52.7 11-point AP, improving over the strongest baseline by 5.7 and 4.4 points. 
The improvement is especially large in rain, where DRUM gains 17.1 all-point AP and 17.3 11-point AP over the strongest baseline. 
Overall, these results show that DRUM is particularly effective when reliability varies spatially and sensor evidence becomes uneven, improving robustness under adverse weather, controlled sensor degradation, and long-range sparsity.

\jh{All aiMotive results are averaged over three random seeds, with standard deviations of $0.3$, $0.5$, and $0.5$ all-point AP on the diverse overall, corner-case mean, and distant overall APs, respectively; the reported gains therefore exceed run-to-run variation by a wide margin.}

\jh{
\paragraph{Ablation Studies.}
\input{Table/ablation}

Table~\ref{tab:ablation} ablates the main components of DRUM.
In w/o Sigmoid Gating, we replace the independent sigmoid gates with softmax-based competitive fusion, keeping all other components; its lower performance indicates that independent modality activation or suppression is more effective than relative competition.
Since this table reports averaged performance, we further compare the two formulations under joint degradation, applying Motion Blur and LiDAR-Fog to the same frames.
As shown in Table~\ref{tab:joint}, the margin widens from $+1.6$ AP on clean inputs to $+2.3$ AP under joint heavy degradation, and reaches $+3.7$ AP in rain.
This is consistent with the two designs: under the softmax constraint $\sum_m w^m = 1$, the fraction of locations where both gates fall below the threshold (set to $0.5$) is exactly zero, whereas DRUM uses this regime ($8.2\%$ on clean inputs, $32.4\%$ without LiDAR), as argued and further ablated in the Technical Supplement.

In w/o ARA, we use global gating from aggregated BEV features instead of region-wise assignment and pooling.
The performance drop across diverse, corner-case, and distant settings indicates the importance of spatially structured reliability regions.
The opposite extreme, w/o Region Bottleneck, estimates reliability independently at each location and is weakest in the distant setting, where sparse observations cannot support per-location estimates.
Removing either $\mathcal{L}_{ent}$ or $\mathcal{L}_{bal}$ further degrades performance, showing that controlled assignment sharpness and balanced region usage both support stable reliability estimation.
We select seven reliability regions based on the analysis in the Technical Supplement, which also characterizes what each region query comes to represent.
}

\jh{
\paragraph{Validation of Modality Reliability Gates.}
\label{sec:gate_reliability_validation}

\input{Figure/Validation}

We now examine whether the estimated reliability actually reflects sensor degradation, rather than acting as a generic learned attention.
The property we verify is the ordinal and selective response predicted by our formulation: as an observation becomes less reliable, the gate of the corresponding modality should decrease, while the gate of an unaffected modality remains intact.
We test this by holding the scene fixed and varying only the degradation severity, so that any change in the gates is attributable to the corruption itself rather than to scene content.

Figure~\ref{fig:severity} shows the resulting dose--response curves.
As blur increases, the camera gate falls from $0.49$ to $0.17$ ($-65\%$), and as fog density increases, the LiDAR gate falls from $0.505$ to $0.438$; both trends hold in every scenario, with the curves differing in offset but not in shape.
At the weakest blur level ($\sigma=1$) the gate does not decrease and in some scenarios rises slightly, indicating that the corruption is too mild to be registered as degradation; the response saturates at the strongest settings.
Crucially, the gate for the \emph{non-degraded} modality remains flat in both panels (dashed lines, varying by less than $0.01$), showing that the gates respond selectively to the degraded stream, not to arbitrary input perturbations.

The same tendency holds under naturally occurring degradation.
At night, where illumination is low, the fraction of locations at which both gates fall below the threshold is $17.8\%$, compared with $5.4\%$ on highways.
Together, these results indicate that the learned gates track modality-specific degradation rather than serving as arbitrary fusion weights.
Acting on this information additionally requires the ability to suppress both modalities at once, which is precisely the behavior isolated in the ablation above.
The Technical Supplement provides reliability map visualizations along with qualitative detection results.
}

\jh{
\paragraph{Generalization Studies.}
\input{Table/unScences}

To examine whether DRUM generalizes beyond aiMotive, we evaluate it on the nuScenes validation set, a widely used benchmark for general 3D object detection.


For nuScenes, Table~\ref{tab:nuscenes_val_comparison} reports the nuScenes validation results without ensemble or test-time augmentation.
DRUM achieves 70.9 mAP and 72.9 NDS, outperforming most fusion methods, including BEVFusion, MSMDFusion, DeepInteraction, and SparseFusion.
Compared with BEVFusion, DRUM improves by 2.4 mAP and 1.5 NDS (1.7 and 1.0 against BEVFusion retrained under our protocol).
Among the uncertainty-aware methods evaluated under the same setting, HyperDUM performs best with 67.8 mAP and 71.0 NDS, and DRUM improves over it by 3.1 mAP and 1.9 NDS.
This gap is consistent with the aiMotive results and indicates that estimating reliability as a spatially structured, non-competitive signal is more effective than prediction-level uncertainty estimation, even on a dataset without controlled degradation.

Although GAFusion achieves the highest accuracy, Table~\ref{tab:computational_overhead} shows that it requires 1{,}138.924B FLOPs, 9.301M parameters, and $1.9\times$ higher latency than DRUM (0.127B FLOPs, 1.393M parameters).
DRUM thus achieves the second-best accuracy with the lowest additional FLOPs and latency, balancing accuracy and efficiency.
}

%% file: Table/aimotive_diverse.tex
\begin{table}[t]
\centering
\scriptsize
\setlength{\tabcolsep}{2pt}
\renewcommand{\arraystretch}{1.08}
\caption{Performance comparison on the aiMotive dataset across diverse scenarios. 
(Metrics: all-point AP/11-point interpolation AP; Overall: AP over pooled predictions)}
\label{tab:aimotive_diverse}
\begin{tabular}{lccccc}
\toprule
\textbf{Method} 
& \textbf{Highway} & \textbf{Urban} & \textbf{Night} & \textbf{Rain} & \textbf{Overall} \\
\midrule
BEVFusion
& 72.6 / 69.1
& 63.7 / 63.5
& 74.7 / 73.1
& 42.8 / 42.8
& 65.7 / 64.8 \\
InfMCD
& \underline{72.6} / \underline{69.7}
& 62.0 / 59.6
& 75.1 / 73.7
& 35.6 / 37.4
& 64.6 / 64.6 \\
InfNoise
& 70.1 / 68.5
& 63.1 / 60.4
& 75.1 / 74.2
& 35.6 / 37.4
& 64.6 / 64.6 \\
PostNet
& 69.2 / 68.0
& 61.4 / 59.8
& 73.3 / 69.0
& 35.0 / 37.6
& 63.1 / 60.2 \\
LDU
& 71.5 / 69.3
& 62.5 / 60.1
& \underline{76.5} / \underline{75.0}
& 40.5 / 41.2
& 64.7 / 64.7 \\
HyperDUM
& 72.2 / 69.6
& \underline{64.8} / \underline{64.5}
& \textbf{76.7} / \textbf{75.2}
& \underline{44.8} / \underline{45.5}
& \underline{66.7} / \underline{66.0} \\
\midrule
\textbf{DRUM (Ours)}
& \textbf{76.7} / \textbf{74.9}
& \textbf{67.2} / \textbf{66.9}
& 75.7 / 74.3
& \textbf{51.3} / \textbf{51.4}
& \textbf{69.1} / \textbf{67.6} \\
\bottomrule
\end{tabular}
\vspace*{-0.5cm}
\end{table}

%% file: Table/aimotive_corner.tex
\begin{table}[t]
\centering
\scriptsize
\setlength{\tabcolsep}{2pt}
\renewcommand{\arraystretch}{1.08}
\caption{Performance on the aiMotive dataset under corner cases, including Motion Blur (MB), Over-Exposure (OE), Under-Exposure (UE), and LiDAR-Fog (LF). (Metrics: all-point AP/11-point interpolation AP)}
\label{tab:aimotive_corner}
\begin{tabular}{lccccc}
\toprule
\textbf{Method} 
& \textbf{MB} & \textbf{OE} & \textbf{UE} & \textbf{LF} & \textbf{Mean} \\
\midrule
BEVFusion
& 64.1 / 63.7 
& 62.4 / 59.3 
& 63.6 / 63.2 
& 65.1 / 65.1 
& 63.8 / 62.8 \\
InfMCD
& 62.0 / 62.0 
& 64.5 / 64.3 
& 63.2 / 63.5 
& 64.3 / 63.8 
& 63.5 / 63.4 \\
InfNoise
& 62.6 / 62.6 
& 64.9 / 64.7 
& 63.2 / 60.1 
& 65.2 / 65.0 
& 64.0 / 63.1 \\
PostNet
& 60.4 / 58.9 
& 63.1 / 60.0 
& 60.2 / 59.2 
& 64.1 / 60.6 
& 62.0 / 59.7 \\
LDU
& 62.1 / 62.2 
& 65.1 / 64.8 
& 62.9 / 60.0 
& 65.5 / 65.1 
& 63.9 / 63.0 \\
HyperDUM
& \underline{64.4} / \underline{64.0} 
& \underline{66.2} / \underline{65.4} 
& \underline{64.2} / \underline{63.9} 
& \underline{65.9} / \underline{65.2} 
& \underline{65.2} / \underline{64.6} \\
\midrule
\textbf{DRUM (Ours)}
& \textbf{68.9} / \textbf{67.5} 
& \textbf{68.9} / \textbf{67.5} 
& \textbf{68.8} / \textbf{67.4} 
& \textbf{67.7} / \textbf{66.9} 
& \textbf{68.6} / \textbf{67.3} \\
\bottomrule
\end{tabular}
\end{table}

%% file: Table/aimotive_distant.tex
\begin{table}[t]
\centering
\scriptsize
\setlength{\tabcolsep}{2pt}
\renewcommand{\arraystretch}{1.08}
\caption{Performance on the aiMotive dataset under distant scenarios ($>$75\,m). 
(Metrics: all-point AP/11-point interpolation AP; Overall: AP over pooled predictions)}
\label{tab:aimotive_distant}
\begin{tabular}{lccccc}
\toprule
\textbf{Method} 
& \textbf{Highway} & \textbf{Urban} & \textbf{Night} & \textbf{Rain} & \textbf{Overall} \\
\midrule
BEVFusion
& \underline{45.6} / 45.3 
& 46.4 / 45.5 
& \underline{44.5} / \underline{45.9} 
& \underline{42.6} / \underline{42.9} 
& 45.8 / 46.9 \\
InfMCD
& 45.6 / \underline{46.3} 
& 38.9 / 38.1 
& 42.1 / 42.0 
& 26.1 / 28.5 
& 40.7 / 41.6 \\
InfNoise
& 40.7 / 40.4 
& 42.4 / 40.9 
& 38.8 / 40.0 
& 29.3 / 32.8 
& 40.9 / 42.0 \\
PostNet
& 41.1 / 40.6 
& 39.5 / 40.2 
& 40.4 / 41.9 
& 28.6 / 29.0 
& 39.4 / 41.7 \\
LDU
& 43.1 / 45.0 
& 40.2 / 41.7 
& 42.9 / 42.5 
& 31.1 / 34.1 
& 40.6 / 42.2 \\
HyperDUM
& 44.9 / 46.1 
& \underline{47.9} / \underline{48.9} 
& 44.4 / \textbf{46.1} 
& 40.5 / 41.6 
& \underline{46.5} / \underline{48.3} 
\\
\midrule
\textbf{DRUM (Ours)}
& \textbf{50.6} / \textbf{50.7}
& \textbf{53.2} / \textbf{54.1}
& \textbf{45.3} / 45.8
& \textbf{59.7} / \textbf{60.2}
& \textbf{52.2} / \textbf{52.7} \\
\bottomrule
\end{tabular}
\vspace*{-0.5cm}
\end{table}

%% file: Table/ablation.tex


\begin{table}[t]
\centering
\scriptsize
\renewcommand{\arraystretch}{0.95}
\caption{Ablation study of DRUM on aiMotive.}
\label{tab:ablation}
\begin{tabular}{lccc}
\toprule
\textbf{Method} & \textbf{Diverse} & \textbf{Corner} & \textbf{Distant} \\
\midrule
\textbf{DRUM}
& \textbf{69.1} / \textbf{67.6} 
& \textbf{68.6} / \textbf{67.3} 
& \textbf{52.2} / \textbf{52.7} \\
\midrule
w/o Sigmoid Gating
& \underline{67.5} / \underline{66.6} 
& \underline{67.1} / \underline{66.4} 
& 49.5 / 49.5 \\
w/o ARA 
& 66.5 / 65.2 
& 65.9 / 64.8 
& 49.1 / 48.6 \\
w/o Region Bottleneck
& 66.8 / 66.5
& 66.5 / 66.2
& 47.4 / 48.1 \\
w/o $\mathcal{L}_{ent}$
& 66.4 / 66.1
& 66.0 / 65.7
& \underline{51.2} / \underline{51.2} \\
w/o $\mathcal{L}_{bal}$
& 67.0 / 65.6
& 66.3 / 65.1
& 49.9 / 50.0 \\
\bottomrule
\end{tabular}
\end{table}

\begin{table}[t]
\centering
\scriptsize
\renewcommand{\arraystretch}{0.95}
\caption{Sigmoid vs.\ softmax gating under joint degradation on aiMotive.}
\label{tab:joint}
\begin{tabular}{lccc}
\toprule
\textbf{Condition} & \textbf{Sigmoid (Ours)} & \textbf{Softmax} & \textbf{$\Delta$} \\
\midrule
Clean
& \textbf{69.1} / \textbf{67.6}
& 67.5 / 66.6
& +1.6 / +1.0 \\
\midrule
MB
& \textbf{68.9} / \textbf{67.5}
& 67.4 / 66.6
& +1.5 / +0.9 \\
LF
& \textbf{67.7} / \textbf{66.9}
& 65.9 / 65.7
& +1.8 / +1.2 \\
MB\,$+$\,LF
& \textbf{67.5} / \textbf{66.8}
& 65.2 / 65.3
& \textbf{+2.3} / \textbf{+1.5} \\
\midrule
MB\,$+$\,LF, rain
& \textbf{51.6} / \textbf{52.1}
& 47.9 / 49.6
& \textbf{+3.7} / \textbf{+2.5} \\
\bottomrule
\end{tabular}
\vspace*{-0.5cm}
\end{table}


%% file: Figure/Validation.tex
\begin{figure}[t]
\centering
\includegraphics[width=\columnwidth]{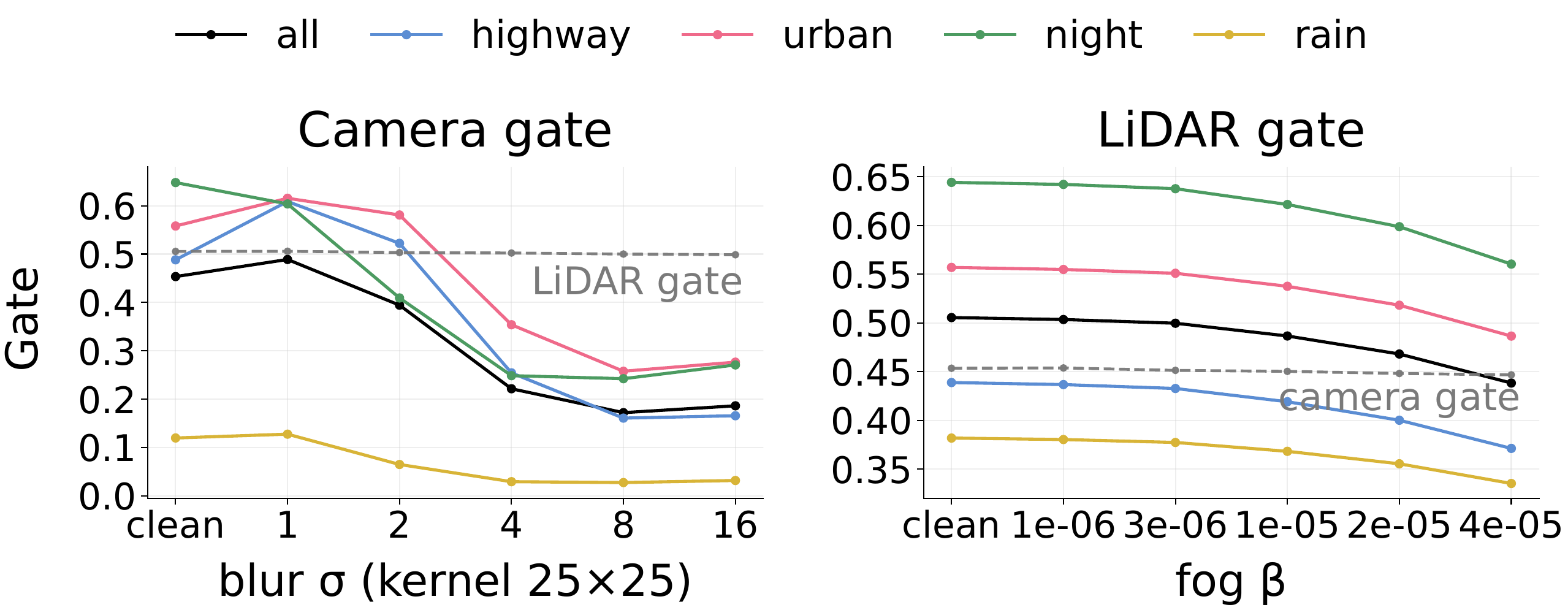}
\caption{Gate response to graded sensor degradation. Solid lines denote the gate of the degraded modality; the dashed line denotes the gate of the intact modality, which stays flat throughout.}
\label{fig:severity}
\vspace*{-0.5cm}
\end{figure}

%% file: Table/unScences.tex



\begin{table}[t]
\centering
\caption{Comparison on the nuScenes validation set.}
\label{tab:nuscenes_val_comparison}

\scriptsize
\renewcommand{\arraystretch}{0.95}

\begin{tabular}{lccc}
\toprule
\textbf{Method} & \textbf{Modality} & \textbf{mAP} $\uparrow$ & \textbf{NDS} $\uparrow$ \\
\midrule
\multicolumn{4}{l}{\textit{\textbf{General LiDAR-camera fusion}}} \\
FUTR3D & CL & 64.5 & 68.3 \\
MVP & CL & 67.1 & 70.8 \\
AutoAlignV2 & CL & 67.1 & 71.2 \\
TransFusion & CL & 67.5 & 71.3 \\
CMT & CL & 67.9 & 70.8 \\
BEVFusion & CL & 68.5 & 71.4 \\
MSMDFusion & CL & 69.3 & 72.1 \\
DeepInteraction & CL & 69.9 & 72.7 \\
SparseFusion & CL & \underline{70.5} & \underline{72.8} \\
GAFusion & CL & \textbf{72.1} & \textbf{73.5} \\
\midrule
\multicolumn{4}{l}{\textit{\textbf{Uncertainty-aware fusion}}} \\
PostNet & CL & 66.7 & 69.9 \\
LDU & CL & 66.9 & 70.2 \\
HyperDUM & CL & \underline{67.8} & \underline{71.0} \\
\midrule
\textbf{DRUM (Ours)} & CL & \textbf{70.9} & \textbf{72.9} \\
\bottomrule
\end{tabular}%

\end{table}

\begin{table}[t]
\centering
\caption{Overhead and latency (RTX 3090, batch 1, FP32).}
\label{tab:computational_overhead}

\scriptsize
\renewcommand{\arraystretch}{0.95}

\begin{tabular}{lccc}
\toprule
\textbf{Method}
& \textbf{$\Delta$FLOPs}
& \textbf{$\Delta$Params}
& \textbf{Latency (ms)} \\
\midrule

\multicolumn{4}{l}{\textit{\textbf{aiMotive}}} \\
LDU
& 264.24M
& 44.04M
& 136.6 \\

HyperDUM
& \textbf{111.84M}
& \underline{1.15M}
& \underline{134.6} \\

\textbf{DRUM (Ours)}
& \underline{258.08M}
& \textbf{0.93M}
& \textbf{121.2} \\

\midrule

\multicolumn{4}{l}{\textit{\textbf{nuScenes}}} \\
DeepInteraction
& 71.491B
& \underline{1.006M}
& 555.6 \\

SparseFusion
& \underline{0.256B}
& \textbf{0.361M}
& \underline{238.1} \\

GAFusion
& 1{,}138.924B
& 9.301M
& 450.1 \\

\textbf{DRUM (Ours)}
& \textbf{0.127B}
& 1.393M
& \textbf{232.0} \\

\bottomrule
\end{tabular}%
\vspace*{-0.5cm}
\end{table}













%% file: sections/5_conclusion.tex
\section{Conclusion}

We presented \textbf{DRUM}, a reliability-aware fusion module for robust multimodal BEV perception. 
DRUM formulates reliability as a spatially structured feature-level control signal and projects region-level reliability estimates into dense maps for adaptive LiDAR-camera fusion. 
This design enables spatially adaptive feature modulation under heterogeneous sensor degradation.

Experiments demonstrate that DRUM improves robustness and supports interpretable reliability-aware fusion. 
On aiMotive, DRUM achieves strong gains across diverse scenarios, controlled corner cases, and long-range detection, while ablation studies validate the importance of region-level reliability modeling and non-competitive gating. 
\jh{Controlled degradation experiments show that the learned gates respond selectively to the degraded modality, and nuScenes results show competitive generalization with low overhead and latency.}

%% file: sections/Acknowledgements.tex
\section*{Acknowledgments}
This work was supported in part by MSIT/IITP (No. RS-2023-00254129, RS-2024-00437633, RS-2024-00459638, RS-2026-25505492), MSIT/NRF (No. RS-2025-00521391, RS-2025-03522980), and KNPA/KIPoT (No. RS-2025-02304983).

%% file: supplement.tex
\pagestyle{plain}
\raggedbottom
\setcounter{figure}{0}
\setcounter{table}{0}
\setcounter{equation}{0}
\setcounter{footnote}{0}
\setcounter{secnumdepth}{2}
\setlength{\parindent}{1pc}
\setlength{\parskip}{0pt}
\renewcommand{\baselinestretch}{1.075}\normalsize
\captionsetup{font=small,labelfont=bf,skip=4pt,justification=centering}
\clubpenalty=10000
\widowpenalty=10000
\displaywidowpenalty=10000
\newenvironment{suppdisplay}[1]{%
  \par\addvspace{9pt plus 2pt minus 1pt}%
  \noindent\begin{minipage}{\linewidth}%
  \captionsetup{type=#1}%
  \centering
}{%
  \end{minipage}\par\addvspace{9pt plus 2pt minus 1pt}%
}
\captionsetup[table]{position=above}
\makeatletter
\renewcommand{\@seccntformat}[1]{\csname the#1\endcsname.\hspace{0.5em}}
\renewcommand{\section}{\@startsection{section}{1}{0pt}%
  {-1.6ex plus -0.5ex minus -0.2ex}{0.9ex plus 0.2ex}{\Large\bfseries\raggedright}}
\renewcommand{\subsection}{\@startsection{subsection}{2}{0pt}%
  {-1.4ex plus -0.5ex minus -0.2ex}{0.7ex plus 0.2ex}{\normalsize\bfseries\raggedright}}
\renewcommand{\paragraph}{\@startsection{paragraph}{4}{0pt}%
  {-1.4ex plus -0.5ex minus -0.2ex}{-1em}{\normalsize\bfseries}}
\makeatother

\newsavebox{\supptablebox}
\newcommand{\suppfit}[1]{%
  \sbox{\supptablebox}{#1}%
  \ifdim\wd\supptablebox>\linewidth
    \resizebox{\linewidth}{!}{\usebox{\supptablebox}}%
  \else
    \usebox{\supptablebox}%
  \fi}

\newcommand{\supptitle}{DRUM: Dense Reliability Utilization Module\\
for Robust Autonomous Driving Perception}

\begin{center}
  {\LARGE\bfseries \supptitle\par}
  \vspace{0.9em}
  {\Large Technical Supplement\par}
  \vspace{0.9em}
  {\large
    Junhyung Kim$^{1}$,
    Mingu Kang$^{2}$,
    YunSeok Choi$^{1,\dagger}$ \\[0.4em]
    $^{1}$Sungkyunkwan University \quad
    $^{2}$Seoul National University \\[0.3em]
    \texttt{\{at100, ys.choi\}@skku.edu} \quad
    \texttt{gms5560@snu.ac.kr}\par}
  \vspace{0.5em}
  {\small $^{\dagger}$Corresponding author\par}
\end{center}
\vspace{0.4em}

\input{appendix/appendix}

%% file: appendix/appendix.tex
\appendix

\setcounter{page}{1}
\crefalias{section}{appendix}
\crefalias{subsection}{appendix}
\crefalias{subsubsection}{appendix}

\input{appendix/probabilistic}
\input{appendix/implementation}
\input{appendix/corner_cases}
\input{appendix/validation}
\input{appendix/Experiments_Details}
\input{appendix/Region_Analysis}
\input{appendix/reliability_map}
\input{appendix/visualization}
\input{appendix/Cost}
\input{appendix/Flops}

%% file: appendix/probabilistic.tex
\section{Probabilistic Interpretation of DRUM}
\label{app:prob_interpretation}

\begingroup

We provide a probabilistic interpretation of DRUM's two core design choices:
non-competitive sigmoid gating and region-based reliability decomposition.
Rather than claiming exact probabilistic inference or optimality guarantees,
we show that DRUM is \emph{consistent with} precision-weighted fusion under a
heteroscedastic observation model, and can be understood as a structured
approximation to spatially varying reliability estimation.

\subsection{Observation Model and Precision Weighting}
\label{app:obs_model}

To motivate the design of DRUM, we introduce a simple generative interpretation.
Suppose that at spatial location $i$, each modality-specific feature
$\mathbf{x}_i^m \in \mathbb{R}^{C_m}$ can be viewed as a noisy observation of a
latent canonical representation $\mathbf{x}^{*,m} \in \mathbb{R}^{C_m}$:
\begin{equation}
    \mathbf{x}_i^m = \mathbf{x}^{*,m} + \boldsymbol{\epsilon}_i^m,
    \qquad
    \boldsymbol{\epsilon}_i^m \sim \mathcal{N}(\mathbf{0},\, (\sigma_i^m)^2 \mathbf{I}_{C_m}),
\label{eq:obs_model}
\end{equation}
where $\sigma_i^m > 0$ is a scene-dependent noise level for modality $m$ at
location $i$. We emphasize that~\eqref{eq:obs_model} is an \emph{interpretive
assumption} adopted for analysis; DRUM does not explicitly optimize a likelihood
derived from this model. Nevertheless, this framing provides a useful reference
point for understanding what reliability-aware fusion should ideally achieve.

Under model~\eqref{eq:obs_model} with independent Gaussian noise, a natural
fusion target is the precision-weighted combination:
\begin{equation}
    \hat{\mathbf{x}}_i
    =
    \frac{\sum_{m=1}^{M} (\sigma_i^m)^{-2}\, \mathbf{x}_i^m}
         {\sum_{m=1}^{M} (\sigma_i^m)^{-2}},
\label{eq:wls}
\end{equation}
which corresponds to the Weighted Least Squares (WLS) solution and the
posterior mean under an uninformative prior. This formulation implies a clear principle:
modalities with smaller $\sigma_i^m$ (more reliable) should contribute more
strongly, while modalities with larger $\sigma_i^m$ (less reliable) should
be suppressed.

DRUM's gate $\mathbf{g}_i^m \in (0,1)^{C_m}$ can be interpreted as a learned proxy for
modality reliability at location $i$. Specifically, we say that $\mathbf{g}_i^m$ is
\emph{consistent with precision weighting} if it satisfies the following
ordinal condition:
\begin{equation}
    g_{i,c}^m > g_{i,c}^{m'}
    \;\Longleftrightarrow\;
    (\sigma_i^m)^{-2} > (\sigma_i^{m'})^{-2},
    \quad \forall\, m \neq m',\; \forall\, c.
\label{eq:monotone}
\end{equation}
We do not claim that DRUM learns to estimate the exact ratio
$(\sigma_i^m)^{-2} / \sum_{m'}(\sigma_i^{m'})^{-2}$;
rather,~\eqref{eq:monotone} captures the weaker property that relative
reliability ordering is preserved, which is sufficient for the gating to
function as an uncertainty-aware selection mechanism.

\subsection{Non-Competitive Gating and Total Confidence}
\label{app:sigmoid}

A key question is whether softmax-based fusion can serve as an alternative
to DRUM's sigmoid gates. Softmax enforces:
\begin{equation}
    \sum_{m=1}^{M} w_i^m = 1,
    \qquad
    w_i^m = \frac{\exp(h_i^m)}{\sum_{m'} \exp(h_i^{m'})},
\label{eq:softmax}
\end{equation}
and in the noiseless limit the WLS estimate~\eqref{eq:wls} is indeed a
normalized weighting---structurally compatible with~\eqref{eq:softmax}.
The normalized weights alone are therefore not the issue.

The limitation of softmax arises when we consider the \emph{total confidence}
of the fused representation. The WLS estimator has posterior variance
$Z_i^{-1} \mathbf{I}$ where $Z_i = \sum_m (\sigma_i^m)^{-2}$. This quantity
varies spatially and encodes how much the fused feature should be trusted
by subsequent layers. Softmax discards $Z_i$ by construction.

\newpage
To see this concretely, consider an unnormalized reliability-gated
representation:
\begin{equation}
    \mathbf{f}_i = \sum_{m=1}^{M} \pi_i^m\, \mathbf{x}_i^m,
    \qquad \pi_i^m = (\sigma_i^m)^{-2},
\label{eq:unnorm}
\end{equation}
whose magnitude $\|\mathbf{f}_i\|$ naturally decreases as all precisions
vanish, i.e., as all modalities degrade simultaneously. This all-modality
degradation regime can be written as:
\begin{equation}
    \sigma_i^m \to \infty \;\;\text{for all } m.
\label{eq:all_degrade}
\end{equation}
Softmax-weighted fusion, by contrast, maintains $\sum_m w_i^m = 1$ regardless
of the degradation level; thus, the weights themselves do not encode the
decrease in total reliability and may pass unreliable evidence forward as if
one modality should still dominate.

More precisely, under the normalization constraint~\eqref{eq:softmax},
the simultaneous suppression event $\{\forall m : w_i^m < \epsilon\}$
is \emph{impossible} whenever $M\epsilon < 1$, because it would imply
$\sum_m w_i^m < M\epsilon < 1$, contradicting the softmax constraint.
Hence, $\max_m w_i^m \geq 1/M$ is guaranteed, preventing the model from
expressing low reliability uniformly across all modalities.

DRUM addresses this by using independent sigmoid gates:
\begin{equation}
    g_{i,c}^m = \sigma(h_{i,c}^m) \in (0,1),
    \qquad
    \text{with } \sum_{m=1}^{M} g_{i,c}^m \;\in\; (0, M),
\label{eq:sigmoid_gate}
\end{equation}
so that $\sum_m g_{i,c}^m$ is unconstrained. By setting all logits $h_{i,c}^m \ll 0$,
the model can place $g_{i,c}^m$ arbitrarily close to zero for all $m$
simultaneously, faithfully representing the all-modality degradation regime.
This design allows the model to represent both the relative reliability
ordering~\eqref{eq:monotone} and the absolute degradation magnitude
associated with~\eqref{eq:all_degrade}, whereas normalized attention primarily
represents relative importance.

\subsection{Region-Based Reliability as Structured Approximation}
\label{app:region}

Estimating reliability independently at every spatial location can be
statistically unstable, especially under sparse or corrupted observations.
DRUM mitigates this by assuming that reliability is spatially structured:
neighboring locations affected by the same degradation factor (occlusion,
range, weather) tend to share similar reliability characteristics.

Formally, let $S_i \in \{1,\ldots,R\}$ be a latent reliability region
variable for location $i$, where $R$ denotes the total number of regions,
consistent with the notation used in the main paper. By the law of total
expectation:
\begin{equation}
    \mathbb{E}\!\left[\mathbf{g}_i^m \mid \mathbf{X}_i\right]
    = \sum_{r=1}^{R}
      \mathbb{E}\!\left[\mathbf{g}_i^m \mid S_i = r,\, \mathbf{X}_i\right]
      \cdot P(S_i = r \mid \mathbf{X}_i).
\label{eq:lte}
\end{equation}
This decomposition follows directly from the law of total expectation for
any choice of the latent region variable $S_i$. DRUM implements a parametric
approximation of~\eqref{eq:lte} on the gating grid:
\begin{equation}
    \mathbf{g}_{\mathrm{lr},j}^m = \sum_{r=1}^{R} A_{j,r}\, \mathbf{g}_r^m,
\label{eq:drum_gate}
\end{equation}
where $A_{j,r} \approx P(S_j = r \mid \mathbf{X}_j)$ is the soft
assignment produced by the Adaptive Region Assignment (ARA) module,
and $\mathbf{g}_r^m \approx \mathbb{E}[\mathbf{g}_{\mathrm{lr},j}^m \mid S_j = r, \mathbf{X}_j]$
is the region-level reliability estimated by the Shared Gating
Network (SGN). The resulting low-resolution reliability map is then
aligned to the original BEV resolution, yielding $\mathbf{g}_i^m$ at location $i$.
We note that~\eqref{eq:drum_gate} is a structured approximation, not an
exact realization of~\eqref{eq:lte}: the true conditional expectation
$\mathbb{E}[\mathbf{g}_{\mathrm{lr},j}^m \mid S_j=r, \mathbf{X}_j]$ may depend on location-specific
features beyond the region index, which DRUM approximates through a shared
$\mathbf{g}_r^m$.

\subsection{The Region Bottleneck as Spatial Regularization}
\label{app:bottleneck}

The decomposition~\eqref{eq:drum_gate} introduces a \emph{region-level
bottleneck}: rather than estimating $\mathbf{g}_{\mathrm{lr},j}^m$ independently at every
location on the gating grid, the model first infers $R$ region prototypes
$\{\mathbf{g}_r^m\}$ and then interpolates them spatially via $\{A_{j,r}\}$.
This can be understood as a form of structured regularization.

To see why, consider the law of total variance applied to the gate:
\begin{equation}
\begin{aligned}
    \mathrm{Var}(\mathbf{g}_i^m \mid \mathbf{X}_i)
    &=
    \underbrace{
    \mathbb{E}_{S_i}\!\left[
    \mathrm{Var}(\mathbf{g}_i^m \mid S_i,\, \mathbf{X}_i)
    \right]
    }_{\text{within-region variance}}
    \\
    &\quad+
    \underbrace{
    \mathrm{Var}_{S_i}\!\left[
    \mathbb{E}(\mathbf{g}_i^m \mid S_i,\, \mathbf{X}_i)
    \right]
    }_{\text{between-region variance}}.
\end{aligned}
\label{eq:ltv}
\end{equation}
The region bottleneck encourages the model to account for the between-region
variance through the soft assignments $A_{j,r}$, and to estimate the
within-region term through the shared prototypes $\mathbf{g}_r^m$. If regions
are well-separated in reliability (large between-region variance relative
to within-region variance), the structured decomposition provides a
meaningful factorization of the reliability map.

We do not claim that~\eqref{eq:drum_gate} formally reduces the
variance of the gate estimator compared to an unconstrained point-wise
baseline---such a guarantee would require assumptions about the
estimation error of $A_{j,r}$ and $\mathbf{g}_r^m$ that we do not make here.
Rather, the interpretation is that the bottleneck \emph{biases} the
model toward spatially coherent reliability maps, which serves as a
desirable inductive prior for BEV perception where degradation is
geometrically structured.

\paragraph{Summary.}
DRUM's design can be understood as a structured approximation to
precision-weighted fusion under the heteroscedastic model~\eqref{eq:obs_model}.
Non-competitive sigmoid gates~\eqref{eq:sigmoid_gate} are consistent with
the ordinal reliability ordering~\eqref{eq:monotone} and can represent
the all-modality degradation regime that normalized attention cannot.
The region decomposition~\eqref{eq:drum_gate} is a parametric approximation
to the law of total expectation~\eqref{eq:lte}, and the region bottleneck
acts as a spatial regularizer by tying together reliability estimates of
locations that share a common degradation context.

\endgroup

%% file: appendix/implementation.tex
\section{Additional Implementation Details}
\label{app:implementation}

\subsection{aiMotive Implementation Details}
\label{app:aimotive_details}

For the aiMotive experiments, we use BEVFusion as the base multimodal fusion architecture. 
DRUM and all uncertainty-aware comparison methods are inserted at the same pre-fusion point, where modality-specific BEV features from the camera and LiDAR streams are available before the final feature aggregation stage. 
This setting allows us to compare different uncertainty-aware fusion modules under a consistent feature representation and training protocol.

Unless otherwise specified, the layers before the inserted module are frozen, while the inserted reliability or uncertainty module and the post-fusion layers are fine-tuned. 
This fine-tuning protocol isolates the contribution of the added module and prevents performance differences from being dominated by changes in the pretrained backbone components. 
The fusion modules of Cocoon and GAFusion used for the additional controlled comparison (\cref{app:controlled_comparisons}) are adapted to the same insertion point and fine-tuned under the same protocol. 
For DRUM, the query dimension is set to 16, the assignment temperature $\tau$ is set to 0.2, and the regularization weights are set to $\lambda_{\mathrm{ent}}=1.0$ and $\lambda_{\mathrm{bal}}=3.0$. 
The modality-specific transformation function is implemented using a $3 \times 3$ convolution, and the dense reliability maps are computed on a stride-2 spatial grid before being aligned with the BEV feature resolution. 
The aiMotive experiments are conducted using four NVIDIA RTX 3090 GPUs with 24GB memory per GPU.
The detailed hyper-parameter settings for aiMotive are summarized in Table~\ref{tab:appendix_aimotive_hyperparams}.

\begin{suppdisplay}{table}
\centering
\small
\setlength{\tabcolsep}{8pt}
\renewcommand{\arraystretch}{1.04}
\caption{Hyper-parameter settings for aiMotive experiments.}
\label{tab:appendix_aimotive_hyperparams}
\suppfit{%
\begin{tabular*}{0.76\linewidth}{@{\extracolsep{\fill}\hspace{\tabcolsep}}l>{\centering\arraybackslash}p{0.41\linewidth}}
\toprule
\textbf{Hyper-parameter} & \textbf{aiMotive} \\
\midrule
Framework & BEVFusion \\
Image backbone & ResNet \\
Learning rate & $3 \times 10^{-4}$ \\
Weight decay & $1 \times 10^{-7}$ \\
Batch size & 4 \\
Training epochs & 200 \\
Early stopping patience & 10 \\
Scheduler & MultiStepLR \\
Query dimension & 16 \\
Temperature $\tau$ & 0.2 \\
Entropy regularization weight $\lambda_{\mathrm{ent}}$ & 1.0 \\
Balance regularization weight $\lambda_{\mathrm{bal}}$ & 3.0 \\
Transformation & $3 \times 3$ convolution \\
Upsampling/downsampling & Stride 2 \\
\bottomrule
\end{tabular*}
}
\end{suppdisplay}

\subsection{nuScenes Implementation Details}
\label{app:nuscenes_details}

For the nuScenes experiments, we implement DRUM using the MMDetection3D framework~\cite{supp-mmdet3d2020}. 
The LiDAR stream is based on VoxelNet~\cite{supp-zhou2018voxelnet}, and the camera stream uses Swin-T~\cite{supp-liu2021swin} with FPN as the image backbone. 
The LiDAR branch is initialized from a pretrained VoxelNet detector, and the camera branch is initialized from a pretrained Swin-T model. 
Following the baseline configuration, the input image resolution is set to $448 \times 800$, and the voxel size is set to $(0.075\,\mathrm{m}, 0.075\,\mathrm{m}, 0.2\,\mathrm{m})$.

For nuScenes comparisons, when the original paper of a baseline method reports end-to-end performance, as in GAFusion~\cite{supp-li2024gafusion}, we follow the corresponding original training and evaluation protocol as closely as possible. 
Thus, such baselines are not evaluated under the frozen pre-fusion fine-tuning protocol used for the controlled aiMotive comparison, but under the protocol intended by their original designs. 
This allows each nuScenes baseline to be compared under the setting reported in its original work, while DRUM is trained and evaluated under the same nuScenes fusion setting for fair comparison.
To complement these reported results, we additionally retrain BEVFusion under exactly the same setting as DRUM (\cref{app:controlled_comparisons}).

We fine-tune DRUM for up to 50 epochs with an early stopping patience of 5 epochs. 
Optimization is performed using AdamW with an initial learning rate of $5 \times 10^{-5}$ and a weight decay of $1 \times 10^{-2}$. 
We use a CosineAnnealingLR scheduler during training.

For DRUM on nuScenes, the query dimension is set to 16, the assignment temperature $\tau$ is set to 0.2, and the regularization weights are set to $\lambda_{\mathrm{ent}}=1.0$ and $\lambda_{\mathrm{bal}}=3.0$. 
The modality-specific transformation function is implemented using a $3 \times 3$ convolution, and the reliability maps are estimated on a stride-2 grid before being aligned with the BEV feature resolution. 
During inference, we do not use test-time augmentation or multi-model ensemble. 
The nuScenes experiments are conducted using sixteen NVIDIA RTX 3090 GPUs with 24GB memory per GPU.
The detailed hyper-parameter settings for nuScenes are summarized in Table~\ref{tab:appendix_nuscenes_hyperparams}.

\begin{suppdisplay}{table}
\centering
\small
\setlength{\tabcolsep}{8pt}
\renewcommand{\arraystretch}{1.04}
\caption{Hyper-parameter settings for nuScenes experiments.}
\label{tab:appendix_nuscenes_hyperparams}
\suppfit{%
\begin{tabular*}{0.76\linewidth}{@{\extracolsep{\fill}\hspace{\tabcolsep}}l>{\centering\arraybackslash}p{0.41\linewidth}}
\toprule
\textbf{Hyper-parameter} & \textbf{nuScenes} \\
\midrule
Framework & MMDetection3D~\cite{supp-mmdet3d2020} \\
LiDAR backbone & VoxelNet~\cite{supp-zhou2018voxelnet} \\
Image backbone & Swin-T~\cite{supp-liu2021swin} + FPN \\
LiDAR initialization & Pretrained VoxelNet \\
Image initialization & Pretrained Swin-T \\
Image resolution & $448 \times 800$ \\
Voxel size & $(0.075\,\mathrm{m}, 0.075\,\mathrm{m}, 0.2\,\mathrm{m})$ \\
Learning rate & $5 \times 10^{-5}$ \\
Weight decay & $1 \times 10^{-2}$ \\
Batch size & 8 \\
Training epochs & 50 \\
Early stopping patience & 5 \\
Optimizer & AdamW \\
Scheduler & CosineAnnealingLR \\
Query dimension & 16 \\
Temperature $\tau$ & 0.2 \\
Entropy regularization weight $\lambda_{\mathrm{ent}}$ & 1.0 \\
Balance regularization weight $\lambda_{\mathrm{bal}}$ & 3.0 \\
Transformation & $3 \times 3$ convolution \\
Upsampling/downsampling & Stride 2 \\
Test-time augmentation & No \\
Ensemble & No \\
\bottomrule
\end{tabular*}
}
\end{suppdisplay}

\subsection{Evaluation Metrics}
\label{app:eval_metrics}

For aiMotive, AP summarizes the precision--recall trade-off of 3D detection 
under the official matching criterion of the benchmark; we report both the 
all-point protocol, which integrates precision over all recall levels, and 
the 11-point interpolation protocol to remain comparable with prior results 
on aiMotive. For nuScenes, we adopt the official benchmark metrics: mAP 
averages per-class AP under center-distance matching thresholds, and NDS 
additionally aggregates translation, scale, orientation, velocity, and 
attribute errors into a single score. We use these metrics because they are 
the standard evaluation protocols of the respective benchmarks and enable 
direct comparison with prior work.

\subsection{Compute Resources}
\label{app:compute_resources}

All experiments are conducted on an internal GPU server using NVIDIA RTX 3090 GPUs. 
The server runs Ubuntu~24.04.3~LTS with Python~3.8.20 and 
PyTorch~1.9.0 (CUDA~11.1, cuDNN~8.0.5); the exact versions of all 
other software libraries and frameworks are provided in the Code Supplement.
For aiMotive, each run is conducted using four NVIDIA RTX 3090 GPUs with 24GB memory per GPU and requires approximately 24 hours, corresponding to about 96 GPU-hours per run. 
The three seeds for the main comparison are fixed to 41, 42, and 43, applied to 
all sources of randomness (Python, NumPy, and PyTorch) through the framework's 
seeding utility.
The total compute used for the reported aiMotive experiments, including the main comparison over three random seeds, ablation studies, controlled corner-case evaluation, long-range evaluation, and additional analysis, exceeds 1,000 GPU-hours. 
For nuScenes, each run is conducted using sixteen NVIDIA RTX 3090 GPUs with 24GB memory per GPU and requires approximately 24 hours, corresponding to about 384 GPU-hours. 
DRUM and the uncertainty-aware comparison methods are each trained once under this setting; because of the cost per run, nuScenes results are reported from a single run rather than averaged over multiple seeds, and we do not conduct additional nuScenes ablations. 
The full research project required additional compute for preliminary debugging and pilot experiments not reported in the paper, but the reported estimates focus on the experiments used for the main paper and Technical Supplement.

\subsection{Asset Licenses and Terms of Use}
\label{app:asset_licenses}

We use existing datasets, frameworks, and pretrained model components in accordance with their respective licenses and terms of use. 
The aiMotive dataset is used for non-commercial research and evaluation purposes under the CC BY-NC-SA 4.0 license, following its official usage terms. 
The nuScenes dataset is also used for non-commercial research and evaluation purposes under the CC BY-NC-SA 4.0 license and the official nuScenes terms of use. 
For implementation, we build on publicly available research frameworks and codebases, including BEVFusion and MMDetection3D, both of which are released under the Apache-2.0 license. 
We also use Swin-T as the camera backbone, whose official implementation is released under the MIT License. 
VoxelNet and other baseline model components are properly credited through citations to their original papers and are used only through publicly available research implementations or pretrained components under their corresponding release terms. 
When releasing our code, we will include attribution, copyright notices, and license information for all third-party assets used in the implementation.

%% file: appendix/corner_cases.tex
\section{Corner-case Generation on aiMotive}
\label{app:corner_cases}

To evaluate robustness under controlled sensor degradation, we construct additional corner-case settings on the aiMotive test set. 
These artificial noise injections are applied only during evaluation and are never observed during training or validation. 
For camera degradation, we consider Motion Blur (MB), Over-Exposure (OE), and Under-Exposure (UE). 
Motion Blur is generated using Gaussian blur with a kernel size of $(25,25)$ and $\sigma=16$. 
Over-Exposure is generated by rescaling the input intensity with the range $(0, \max(x)/2)$ to $(0,255)$, while Under-Exposure is generated by rescaling the range $(\max(x)/2, \max(x))$ to $(0,255)$. 
For LiDAR degradation, we apply LiDAR-Fog (LF) using foggification with $\beta=1\times10^{-5}$.

\begin{suppdisplay}{table}
\centering
\small
\setlength{\tabcolsep}{6pt}
\renewcommand{\arraystretch}{1.08}
\caption{Configuration for aiMotive artificial noise injections. These injections are applied only to the test set during evaluation and are not used during training or validation.}
\label{tab:appendix_corner_case_config}
\suppfit{%
\begin{tabular}{ll}
\toprule
\textbf{Corner Case} & \textbf{Configuration} \\
\midrule
Motion Blur (MB) 
& GaussianBlur, kernel size $(25,25)$, $\sigma=16$ \\
Over-Exposure (OE) 
& rescale intensity, in range $(0, \max(x)/2)$, out range $(0,255)$ \\
Under-Exposure (UE) 
& rescale intensity, in range $(\max(x)/2, \max(x))$, out range $(0,255)$ \\
LiDAR-Fog (LF) 
& Foggification with $\beta=1\times10^{-5}$ \\
\bottomrule
\end{tabular}
}
\end{suppdisplay}

%% file: appendix/validation.tex
\jh{
\section{Controlled Degradation Protocol for Gate Validation}
\label{app:controlled_degradation_protocol}
This section details the protocol used for the gate validation experiment in the main paper.
The purpose of the analysis is to examine whether the modality gates respond in the expected direction when one sensor stream is progressively degraded, while the other stream and the scene content are left unchanged.
We use two representative corruptions: Gaussian blur for the camera stream and fog simulation for the LiDAR stream.

\paragraph{Camera motion blur.}
Blur is applied only to the normalized RGB image channels; the point cloud, the remaining inputs, and all labels are left unchanged.
We use a fixed Gaussian kernel of size $(25,25)$ and sweep the standard deviation over $\sigma \in \{1,2,4,8,16\}$, together with the uncorrupted input as the reference point.
The setting $\sigma=16$ corresponds to the heavy motion blur used in the corner-case evaluation, and the weaker levels interpolate between the clean input and that setting.

\paragraph{LiDAR fog.}
Fog simulation is applied only to the point cloud used in the forward pass; the images and all labels are left unchanged.
Following the BetaRandomization-style approximation used for the LiDAR-Fog corner case, which models distance-dependent attenuation and point dropout, we sweep the extinction coefficient over $\beta \in \{1\times10^{-6}, 3\times10^{-6}, 1\times10^{-5}, 2\times10^{-5}, 4\times10^{-5}\}$, again together with the uncorrupted input.
The setting $\beta=1\times10^{-5}$ corresponds to the LiDAR-Fog corner case.
Since the simulation involves stochastic sampling, larger $\beta$ increases the expected severity of attenuation and dropout rather than applying a deterministic transformation.

\paragraph{Gate measurement.}
For each corruption level we run inference over the full validation set and record the dense reliability maps $G^c$ and $G^l$.
Each map is reduced to a scalar per frame by averaging over channels and spatial locations, and the resulting values are averaged over frames, both overall and separately for each driving scenario.
At every level we record the gate of the degraded modality together with the gate of the modality whose input was not modified, since comparing the two isolates whether the gates respond specifically to the corrupted stream: a generic sensitivity to input perturbation would move both.

\paragraph{Low-confidence regions.}
For the analysis of naturally occurring degradation we additionally report the fraction of BEV locations at which both gates fall below a reliability threshold of $0.5$, the midpoint of the normalized reliability range.
This quantity is reported per scenario on the uncorrupted validation set, and measures how often the model treats neither modality as informative at a given location.

\subsection{Localized Degradation}
\label{app:localized_degradation}
The graded experiment above corrupts an entire sensor stream, so it shows that the gates respond to the degraded modality but not where in the BEV space they respond.
To test whether gate changes concentrate in the regions that are actually degraded, we additionally corrupt only part of a scene.

\paragraph{Protocol.}
We divide the front camera image into left, center, and right thirds and map each third to BEV space by projecting every BEV cell onto the image plane with the calibrated camera intrinsics and extrinsics; the cells that project into a third form the corresponding BEV region.
All corruptions are applied at evaluation time only, on the full aiMotive validation set, using the originally trained checkpoints; the scenes and labels are unchanged.
For each corrupted input, the gate at every BEV cell is compared with the gate of the same cell in the same scene under the clean input, and we report the mean relative change inside and outside the corrupted region.
We also report a cell-level AUROC that measures how well the gate decrease separates corrupted from uncorrupted cells.
As a reference, we evaluate the w/o Region Bottleneck variant from the main paper, which predicts gates independently at each location with a nearly identical parameter count (2.055M vs.\ 2.062M for the full fusion module).

\paragraph{LiDAR.}
We remove all LiDAR points that project into one third of the front camera image.
As shown in Table~\ref{tab:localized_lidar}, DRUM lowers the LiDAR gate by 2.9--3.5\% inside the corrupted region, while the change outside stays within 0.04\%, and the suppression follows the corrupted region as it moves from left to right.
The cell-level AUROC is 0.733--0.768 for DRUM, whereas w/o Region Bottleneck stays near chance at 0.475--0.551.

\begin{suppdisplay}{table}
\centering
\small
\renewcommand{\arraystretch}{1.08}
\caption{LiDAR gate response to localized point removal on aiMotive. Gate changes are relative to the clean input at the same BEV cells.}
\label{tab:localized_lidar}
\begin{tabular}{lcccc}
\toprule
 & \multicolumn{2}{c}{\textbf{DRUM}} & \multicolumn{2}{c}{\textbf{w/o Region Bottleneck}} \\
\cmidrule(lr){2-3}\cmidrule(lr){4-5}
\textbf{Removed region} & \textbf{Change (inside / outside)} & \textbf{AUROC} & \textbf{Change (inside / outside)} & \textbf{AUROC} \\
\midrule
Left third   & $-3.2\%$ / $-0.01\%$ & \textbf{0.733} & $-0.03\%$ / $0.00\%$ & 0.496 \\
Center third & $-2.9\%$ / $-0.04\%$ & \textbf{0.768} & $+0.09\%$ / $-0.02\%$ & 0.475 \\
Right third  & $-3.5\%$ / $-0.03\%$ & \textbf{0.761} & $-0.20\%$ / $0.00\%$ & 0.551 \\
\bottomrule
\end{tabular}
\end{suppdisplay}

\paragraph{Camera.}
We apply the Gaussian blur of the heaviest motion-blur setting (kernel $25\times25$, $\sigma=16$) only to the center third of the front camera image and measure the activation-weighted camera gate, together with the detection AP of objects inside the corresponding BEV region.
As shown in Table~\ref{tab:localized_camera}, DRUM lowers the camera gate by 47\% inside the blurred region and by 2\% outside, with stronger suppression inside than outside in 87\% of the frames and a cell-level AUROC of 0.72.
Without the region bottleneck, the gate inside the blurred region instead increases by 2.7\%.
The selective response is accompanied by a smaller loss in the same region: the AP of DRUM drops by 0.8 points, compared with 2.3 points for w/o Region Bottleneck and 3.3 points for BEVFusion.

\begin{suppdisplay}{table}
\centering
\small
\renewcommand{\arraystretch}{1.08}
\captionsetup{singlelinecheck=false}
\caption{Camera gate response and regional detection AP (all-point) under blur applied\\to the center third of the front camera image on aiMotive.}
\label{tab:localized_camera}
\begin{tabular}{lccc}
\toprule
\textbf{Method} & \textbf{Gate change (inside / outside)} & \textbf{Stronger inside (frames)} & \textbf{Regional AP (clean $\rightarrow$ blur)} \\
\midrule
\textbf{DRUM} & $\mathbf{-47\%}$ / $-2\%$ & \textbf{87\%} & \textbf{71.7} $\rightarrow$ \textbf{70.9} \\
w/o Region Bottleneck & $+2.7\%$ / $0.0\%$ & 27\% & 66.8 $\rightarrow$ 64.5 \\
BEVFusion & -- & -- & 55.4 $\rightarrow$ 52.1 \\
\bottomrule
\end{tabular}
\end{suppdisplay}

Together, these results indicate that the gates respond to where the degradation occurs, not only to which modality is degraded, and that the region bottleneck is responsible for this spatial selectivity.
Because the scene content is identical across the three LiDAR conditions, the moving suppression cannot be explained by a fixed spatial or semantic preference.
The gates nonetheless remain learned reliability proxies rather than calibrated uncertainty estimates.
}

%% file: appendix/Experiments_Details.tex
\newpage
\section{Additional Experimental Results}
\label{app:additional_experimental_results}
\subsection{Effect of the Number of Reliability Regions}
\label{app:region_number_results}
We analyze the effect of the number of latent reliability regions on aiMotive, varying the number of regions from 3 to 11.
Tables~\ref{tab:app_region_diverse}, \ref{tab:app_region_corner}, and \ref{tab:app_region_distant} report results under diverse scenes, corner cases, and distant scenarios, respectively, and Figure~\ref{fig:ablation} summarizes the same trends together with the resulting model complexity.
Overall, seven regions provide the best overall AP under diverse scenes and the best mean AP under corner cases, and the best 11-point AP in distant scenarios.
Using too few regions limits the ability to capture spatially heterogeneous reliability patterns, while using too many regions can fragment the BEV space and lead to less stable reliability estimation.
Although some individual scenarios favor different region numbers, seven regions give the most consistent trade-off across evaluation settings.
The long-range setting is more sensitive to this choice than the others, reflecting the sparse sensor evidence available beyond 75 meters.
Figure~\ref{fig:ablation}(d) further reports the computational cost as the number of regions increases; although both parameters and FLOPs grow gradually, the overhead remains moderate, indicating that region-level reliability modeling improves robustness without introducing excessive computational cost.
Based on these results, we use seven reliability regions as the default configuration in all main experiments.

\begingroup
\renewcommand{\baselinestretch}{1.02}\normalsize
\input{Figure/ablation}
\begin{suppdisplay}{table}
\captionsetup{singlelinecheck=false}
\small
\setlength{\tabcolsep}{6pt}
\renewcommand{\arraystretch}{1.00}
\caption{Effect of the number of reliability regions on aiMotive under diverse scenes.\\
(Metrics: all-point AP/11-point interpolation AP)}
\label{tab:app_region_diverse}
\suppfit{%
\begin{tabular*}{0.84\linewidth}{@{\extracolsep{\fill}\hspace{\tabcolsep}}lccccc}
\toprule
\textbf{Region} 
& \textbf{Highway} & \textbf{Urban} & \textbf{Night} & \textbf{Rain} & \textbf{Overall} \\
\midrule
3  
& \textbf{77.7} / \textbf{74.7}
& 65.8 / 65.3
& 74.0 / 72.5
& 44.7 / 45.4
& 66.9 / 65.3 \\
5  
& \underline{76.8} / \underline{75.0}
& \underline{66.5} / \underline{66.3}
& \textbf{76.4} / \textbf{74.8}
& \underline{51.0} / \underline{50.5}
& 67.7 / 66.6 \\
7  
& 76.7 / 74.9 
& \textbf{67.2} / \textbf{66.9} 
& \underline{75.7} / \underline{74.3} 
& \textbf{51.3} / \textbf{51.4} 
& \textbf{69.1} / \textbf{67.6} \\
9  
& 76.2 / 73.5
& 65.8 / 65.3
& 73.5 / 71.5
& 47.8 / 48.2
& \underline{67.6} / \underline{65.7} \\
11 
& 76.1 / 73.7
& 66.0 / 65.5
& 74.0 / 72.2
& 44.4 / 45.9
& 67.5 / 65.8 \\
\bottomrule
\end{tabular*}
}
\end{suppdisplay}
\begin{suppdisplay}{table}
\captionsetup{singlelinecheck=false}
\small
\setlength{\tabcolsep}{6pt}
\renewcommand{\arraystretch}{1.00}
\caption{Effect of the number of reliability regions on aiMotive under corner cases.\\
(Metrics: all-point AP/11-point interpolation AP)}
\label{tab:app_region_corner}
\suppfit{%
\begin{tabular*}{0.84\linewidth}{@{\extracolsep{\fill}\hspace{\tabcolsep}}lccccc}
\toprule
\textbf{Region} 
& \textbf{MB} & \textbf{OE} & \textbf{UE} & \textbf{LF} & \textbf{Mean} \\
\midrule
3  
& 66.8 / 65.3
& 66.8 / 65.2
& 66.8 / 65.2
& 65.3 / 64.3
& 66.4 / 65.0 \\
5  
& \underline{68.4} / \underline{67.0}
& \underline{68.4} / \underline{67.0}
& \underline{68.5} / \underline{67.0}
& \underline{67.0} / \underline{66.1}
& \underline{68.1} / \underline{66.8} \\
7  
& \textbf{68.9} / \textbf{67.5} 
& \textbf{68.9} / \textbf{67.5} 
& \textbf{68.8} / \textbf{67.4} 
& \textbf{67.7} / \textbf{66.9} 
& \textbf{68.6} / \textbf{67.3} \\
9  
& 67.3 / 65.5
& 67.4 / 65.6
& 67.3 / 65.5
& 66.1 / 64.9
& 67.0 / 65.4 \\
11 
& 67.5 / 65.8
& 66.8 / 65.3
& 66.9 / 65.4
& 65.8 / 64.8
& 66.8 / 65.4 \\
\bottomrule
\end{tabular*}
}
\end{suppdisplay}
\begin{suppdisplay}{table}
\captionsetup{singlelinecheck=false}
\small
\setlength{\tabcolsep}{6pt}
\renewcommand{\arraystretch}{1.00}
\caption{Effect of the number of reliability regions on aiMotive under distant scenarios ($>$75\,m).\\
(Metrics: all-point AP/11-point interpolation AP)}
\label{tab:app_region_distant}
\suppfit{%
\begin{tabular*}{0.84\linewidth}{@{\extracolsep{\fill}\hspace{\tabcolsep}}lccccc}
\toprule
\textbf{Region} 
& \textbf{Highway} & \textbf{Urban} & \textbf{Night} & \textbf{Rain} & \textbf{Overall} \\
\midrule
3  
& \textbf{55.4} / \textbf{55.6}
& 50.4 / 50.8
& 38.1 / 40.0
& \textbf{63.4} / \textbf{62.7}
& 51.8 / 52.3 \\
5  
& 51.0 / 50.7
& 52.0 / \underline{53.4}
& \underline{48.0} / \underline{49.7}
& 55.9 / 56.5
& 51.7 / \underline{52.6} \\
7  
& 50.6 / 50.7
& \textbf{53.2} / \textbf{54.1}
& 45.3 / 45.8
& \underline{59.7} / \underline{60.2}
& \underline{52.2} / \textbf{52.7} \\
9  
& 51.8 / 52.1
& 51.6 / 51.4
& \textbf{54.1} / \textbf{53.3}
& 51.9 / 51.4
& \textbf{52.4} / 52.1 \\
11 
& \underline{51.4} / \underline{52.4}
& \underline{52.8} / 53.9
& 47.8 / 48.5
& 55.1 / 55.4
& 51.8 / 52.5 \\
\bottomrule
\end{tabular*}
}
\end{suppdisplay}
\endgroup
\newpage
\jh{
\subsection{Ablation Results}
\label{app:ablation_results}
We further provide detailed ablation results for each evaluation setting. 
Tables~\ref{tab:app_ablation_diverse}, \ref{tab:app_ablation_corner}, and \ref{tab:app_ablation_distant} show that removing ARA, replacing the region bottleneck with per-location estimation, removing sigmoid gating, or removing either regularization term consistently degrades performance. 
These results confirm that latent reliability regions, independent modality gating, and stable region assignment are all important for DRUM.

Individual cells occasionally favor a reduced variant.
The most pronounced case is the distant-night setting in Table~\ref{tab:app_ablation_distant}, where w/o ARA reaches 54.8 all-point AP against 45.3 for the full model.
Two factors account for this.
First, the setting is a high-variance regime: it contains only 1,080 annotated boxes, its standard deviation across three random seeds is 1.4 all-point AP compared with 0.5 for the distant overall AP, and across epochs of a single training run its AP fluctuates by up to 9.2 points, which is comparable to the observed gap.
Second, it is the setting in which the assumption behind ARA is weakest.
ARA is designed to exploit reliability that varies across BEV locations, whereas low illumination degrades the camera stream globally rather than in spatially localized regions, leaving little heterogeneous structure for the latent regions to capture.

The opposite pattern appears in rain, where degradation is spatially heterogeneous and removing ARA costs 15.9 all-point AP in the same distant setting.
Taken together, these observations indicate that the gain from ARA scales with the spatial heterogeneity of degradation, and that the distant-night result reflects both this dependence and the variance of a small evaluation subset rather than a deficiency of the module.
}
\begin{suppdisplay}{table}
\captionsetup{singlelinecheck=false}
\small
\setlength{\tabcolsep}{6pt}
\renewcommand{\arraystretch}{1.22}
\caption{Ablation study on aiMotive under diverse scenarios.\\
(Metrics: all-point AP/11-point interpolation AP)}
\label{tab:app_ablation_diverse}
\suppfit{%
\begin{tabular*}{0.84\linewidth}{@{\extracolsep{\fill}\hspace{\tabcolsep}}lccccc}
\toprule
\textbf{Method} 
& \textbf{Highway} & \textbf{Urban} & \textbf{Night} & \textbf{Rain} & \textbf{Overall} \\
\midrule
\textbf{DRUM}
& \underline{76.7} / \underline{74.9}
& \textbf{67.2} / \textbf{66.9}
& \textbf{75.7} / \textbf{74.3}
& \textbf{51.3} / \textbf{51.4}
& \textbf{69.1} / \textbf{67.6} \\
\midrule
w/o Sigmoid Gating
& 74.5 / 73.5
& \underline{66.0} / \underline{66.2}
& 74.7 / \underline{73.7}
& \underline{50.8} / \underline{51.2}
& \underline{67.5} / \underline{66.6} \\
w/o ARA
& 74.0 / 72.1
& 65.3 / 65.0
& 74.6 / 72.9
& 37.4 / 40.6
& 66.5 / 65.2 \\
w/o Region Bottleneck
& 74.3 / 70.7
& 65.0 / 61.4
& 74.7 / 70.2
& 42.3 / 43.0
& 66.8 / 66.5 \\
w/o $\mathcal{L}_{ent}$
& \textbf{76.8} / \textbf{75.5}
& 64.4 / 61.3
& 70.6 / 67.6
& 41.4 / 43.6
& 66.4 / 66.1 \\
w/o $\mathcal{L}_{bal}$
& 76.4 / 74.5
& 64.4 / 64.1
& \underline{75.1} / 72.9
& 41.6 / 42.8
& 67.0 / 65.6 \\
\bottomrule
\end{tabular*}
}
\end{suppdisplay}
\begin{suppdisplay}{table}
\captionsetup{singlelinecheck=false}
\small
\setlength{\tabcolsep}{6pt}
\renewcommand{\arraystretch}{1.22}
\caption{Ablation study on aiMotive under corner-case scenarios.\\
(Metrics: all-point AP/11-point interpolation AP)}
\label{tab:app_ablation_corner}
\suppfit{%
\begin{tabular*}{0.84\linewidth}{@{\extracolsep{\fill}\hspace{\tabcolsep}}lccccc}
\toprule
\textbf{Method} 
& \textbf{MB} & \textbf{OE} & \textbf{UE} & \textbf{LF} & \textbf{Mean} \\
\midrule
\textbf{DRUM}
& \textbf{68.9} / \textbf{67.5}
& \textbf{68.9} / \textbf{67.5}
& \textbf{68.8} / \textbf{67.4}
& \textbf{67.7} / \textbf{66.9}
& \textbf{68.6} / \textbf{67.3} \\
\midrule
w/o Sigmoid Gating
& \underline{67.4} / \underline{66.6}
& \underline{67.4} / \underline{66.5}
& \underline{67.7} / \underline{66.6}
& \underline{65.9} / 65.7
& \underline{67.1} / \underline{66.4} \\
w/o ARA
& 66.3 / 65.1
& 66.4 / 65.1
& 66.2 / 65.0
& 64.8 / 64.2
& 65.9 / 64.8 \\
w/o Region Bottleneck
& 66.6 / 66.3
& 66.7 / 66.4
& 66.9 / 66.5
& 65.6 / \underline{65.8}
& 66.5 / 66.2 \\
w/o $\mathcal{L}_{ent}$
& 66.4 / 66.0
& 66.4 / 66.0
& 66.4 / 66.0
& 64.8 / 64.9
& 66.0 / 65.7 \\
w/o $\mathcal{L}_{bal}$
& 66.9 / 65.5
& 66.6 / 65.2
& 66.5 / 65.1
& 65.5 / 64.7
& 66.3 / 65.1 \\
\bottomrule
\end{tabular*}
}
\end{suppdisplay}
\begin{suppdisplay}{table}
\captionsetup{singlelinecheck=false}
\small
\setlength{\tabcolsep}{6pt}
\renewcommand{\arraystretch}{1.22}
\caption{Ablation study on aiMotive under distant scenarios ($>$75\,m).\\
(Metrics: all-point AP/11-point interpolation AP)}
\label{tab:app_ablation_distant}
\suppfit{%
\begin{tabular*}{0.84\linewidth}{@{\extracolsep{\fill}\hspace{\tabcolsep}}lccccc}
\toprule
\textbf{Method} 
& \textbf{Highway} & \textbf{Urban} & \textbf{Night} & \textbf{Rain} & \textbf{Overall} \\
\midrule
\textbf{DRUM}
& 50.6 / 50.7
& \textbf{53.2} / \textbf{54.1}
& 45.3 / 45.8
& \textbf{59.7} / \textbf{60.2}
& \textbf{52.2} / \textbf{52.7} \\
\midrule
w/o Sigmoid Gating
& 47.6 / 49.3
& 50.9 / 49.1
& 46.7 / 46.9
& \underline{53.0} / \underline{52.7}
& 49.5 / 49.5 \\
w/o ARA
& 48.7 / 48.5
& 49.1 / 48.4
& \textbf{54.8} / \textbf{54.5}
& 43.8 / 43.2
& 49.1 / 48.6 \\
w/o Region Bottleneck
& 45.4 / 46.0
& 48.0 / 49.3
& 48.5 / 49.2
& 47.8 / 47.7
& 47.4 / 48.1 \\
w/o $\mathcal{L}_{ent}$
& \textbf{51.8} / \textbf{52.8}
& \underline{51.7} / \underline{51.8}
& \underline{51.1} / \underline{51.1}
& 50.1 / 49.4
& \underline{51.2} / \underline{51.2} \\
w/o $\mathcal{L}_{bal}$
& \underline{51.5} / \underline{51.1}
& 48.4 / 47.6
& 50.1 / 50.4
& 49.7 / 50.8
& 49.9 / 50.0 \\
\bottomrule
\end{tabular*}
}
\end{suppdisplay}
\newpage
\begingroup
\renewcommand{\baselinestretch}{1.12}\normalsize
\subsection{Additional Controlled Comparisons}
\label{app:controlled_comparisons}

\paragraph{Recent fusion methods on aiMotive.}
To broaden the controlled comparison beyond uncertainty-aware methods, we adapt the fusion modules of Cocoon~\cite{supp-cho2025cocoon} and GAFusion~\cite{supp-li2024gafusion} to the aiMotive setting.
Both are inserted at the same pre-fusion point of the same BEVFusion backbone and fine-tuned under the same protocol as DRUM (\cref{app:aimotive_details}).
As shown in Table~\ref{tab:app_recent_aimotive}, DRUM outperforms both methods under diverse scenarios.

\begin{suppdisplay}{table}
\centering
\small
\renewcommand{\arraystretch}{1.17}
\caption{Controlled comparison with recent fusion methods on aiMotive under diverse scenarios. All methods share the backbone, insertion point, and fine-tuning protocol. (Metrics: overall all-point AP/11-point interpolation AP)}
\label{tab:app_recent_aimotive}
\begin{tabular*}{0.57\linewidth}{@{\extracolsep{\fill}\hspace{\tabcolsep}}lc}
\toprule
\textbf{Method} & \textbf{Overall} \\
\midrule
Cocoon~\cite{supp-cho2025cocoon} & 66.4 / 66.2 \\
GAFusion~\cite{supp-li2024gafusion} & 65.5 / 64.9 \\
\textbf{DRUM (Ours)} & \textbf{69.1} / \textbf{67.6} \\
\bottomrule
\end{tabular*}
\end{suppdisplay}

\paragraph{Retrained BEVFusion on nuScenes.}
Most general fusion results in the main nuScenes table are taken from the original papers and follow different training protocols.
To isolate the contribution of DRUM from such differences, we retrain BEVFusion under exactly the same nuScenes setting as DRUM, sharing the sensor backbones, input configuration, optimization and fine-tuning settings, training schedule, and evaluation protocol; neither model uses data augmentation.
As shown in Table~\ref{tab:app_matched_bevfusion}, the retrained BEVFusion is stronger than its reported result, and DRUM still improves over it by 1.7 mAP and 1.0 NDS.
Both the retrained BEVFusion and DRUM results come from a single training run.

\begin{suppdisplay}{table}
\centering
\small
\renewcommand{\arraystretch}{1.17}
\caption{Comparison with BEVFusion retrained under the same protocol as DRUM on the nuScenes validation set.}
\label{tab:app_matched_bevfusion}
\begin{tabular*}{0.57\linewidth}{@{\extracolsep{\fill}\hspace{\tabcolsep}}lcc}
\toprule
\textbf{Method} & \textbf{mAP} $\uparrow$ & \textbf{NDS} $\uparrow$ \\
\midrule
BEVFusion (reported)~\cite{supp-liu2023bevfusion} & 68.5 & 71.4 \\
BEVFusion (retrained, same protocol) & 69.2 & 71.9 \\
\textbf{DRUM (Ours)} & \textbf{70.9} & \textbf{72.9} \\
\bottomrule
\end{tabular*}
\end{suppdisplay}

\subsection{Joint Suppression and Gate Amplitude}
\label{app:gate_sum}
The sigmoid--softmax comparison in the main paper changes two properties at once: whether the modalities compete, and how large the total gate can be.
We therefore examine the gates of the trained model under joint degradation and run controlled ablations on the gate sum.

\paragraph{Joint suppression.}
Table~\ref{tab:app_joint_suppression} reports the mean camera and LiDAR gates and the fraction of BEV cells at which both gates decrease relative to the same cells under the clean input.
Each single corruption mainly lowers the gate of the corrupted modality, whereas under combined corruption both gates fall at the same location in 31.4\% of the cells, rising to 51.9\% in rain, where the mean gate sum drops from 0.958 to 0.396.

\begin{suppdisplay}{table}
\centering
\small
\renewcommand{\arraystretch}{1.17}
\caption{Mean gates and joint suppression rate of DRUM on aiMotive under Motion Blur (MB), LiDAR-Fog (LF), and their combination. Joint suppression is the fraction of BEV cells at which both gates decrease relative to the clean input.}
\label{tab:app_joint_suppression}
\begin{tabular*}{0.76\linewidth}{@{\extracolsep{\fill}\hspace{\tabcolsep}}lcccc}
\toprule
\textbf{Condition} & \textbf{Camera gate} & \textbf{LiDAR gate} & \textbf{Gate sum} & \textbf{Joint suppression} \\
\midrule
Clean & 0.453 & 0.505 & 0.958 & -- \\
MB & 0.186 & 0.499 & 0.685 & 29.1\% \\
LF & 0.442 & 0.486 & 0.928 & 22.3\% \\
MB+LF & 0.178 & 0.480 & 0.658 & 31.4\% \\
MB+LF, Rain & 0.030 & 0.366 & 0.396 & \textbf{51.9\%} \\
\bottomrule
\end{tabular*}
\end{suppdisplay}

\endgroup
\newpage
\paragraph{Gate-sum ablation.}
We constrain the gate sum $s = g^{c} + g^{l}$ in two ways.
\emph{Low-sum} rescales the gates to $s=1$ whenever $s<1$, removing the ability to attenuate both modalities below a unit total, and \emph{High-sum} rescales them to $s=1$ whenever $s>1$, removing the ability to amplify above a unit total.
Both constraints are applied during training and inference, and each model is retrained from scratch under the same protocol as DRUM.
As shown in Table~\ref{tab:app_gate_sum}, Low-sum degrades performance in every condition and loses 20.7 all-point AP under MB+LF in rain, whereas High-sum loses 2.9 AP in the same condition and softmax, which fixes $s=1$, loses 3.7 AP.
Since joint suppression and a reduced total gate are mathematically coupled, we do not claim to separate the two effects; the results show that the ability to lower the total gate below one, which joint suppression requires, is important for robust detection under joint degradation.

\begin{suppdisplay}{table}
\centering
\small
\renewcommand{\arraystretch}{1.08}
\caption{Gate-sum ablation on aiMotive. Low-sum prevents the gate sum from falling below one, High-sum prevents it from exceeding one, and softmax fixes it to one. (Metrics: all-point AP/11-point interpolation AP)}
\label{tab:app_gate_sum}
\begin{tabular*}{0.76\linewidth}{@{\extracolsep{\fill}\hspace{\tabcolsep}}lcccc}
\toprule
\textbf{Condition} & \textbf{DRUM} & \textbf{Low-sum} & \textbf{High-sum} & \textbf{Softmax} \\
\midrule
Clean & \textbf{69.1} / \textbf{67.6} & 66.4 / 65.0 & 68.8 / 67.0 & 67.5 / 66.6 \\
MB & \textbf{68.9} / \textbf{67.5} & 65.7 / 64.4 & 68.1 / 66.6 & 67.4 / 66.6 \\
LF & \textbf{67.7} / \textbf{66.9} & 64.2 / 63.6 & 66.7 / 65.9 & 65.9 / 65.7 \\
MB+LF & \textbf{67.5} / \textbf{66.8} & 63.4 / 63.0 & 66.0 / 65.4 & 65.2 / 65.3 \\
MB+LF, Rain & \textbf{51.6} / \textbf{52.1} & 30.9 / 31.4 & 48.7 / 50.7 & 47.9 / 49.6 \\
\bottomrule
\end{tabular*}
\end{suppdisplay}

%% file: Figure/ablation.tex
\begin{suppdisplay}{figure}
\centering
\includegraphics[width=0.7\textwidth]{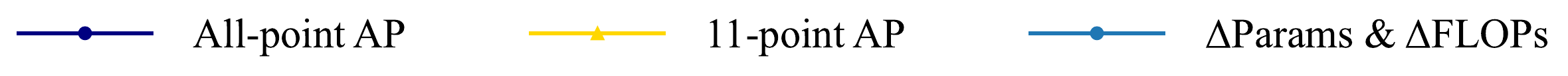}

\begin{minipage}[t]{0.24\textwidth}
\centering
\includegraphics[width=\linewidth]{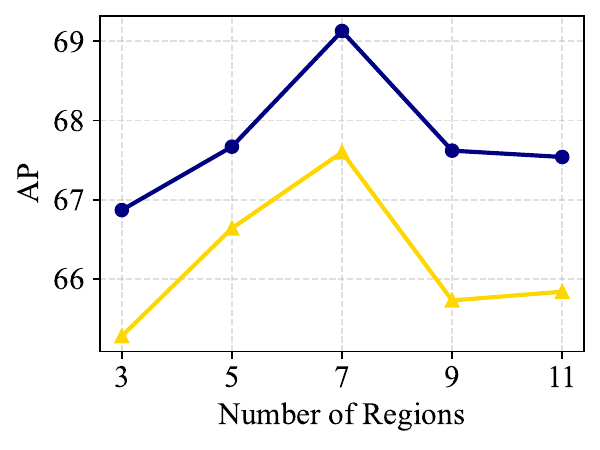}\\
\small\textbf{(a) Diverse scenes}
\end{minipage}
\hfill
\begin{minipage}[t]{0.24\textwidth}
\centering
\includegraphics[width=\linewidth]{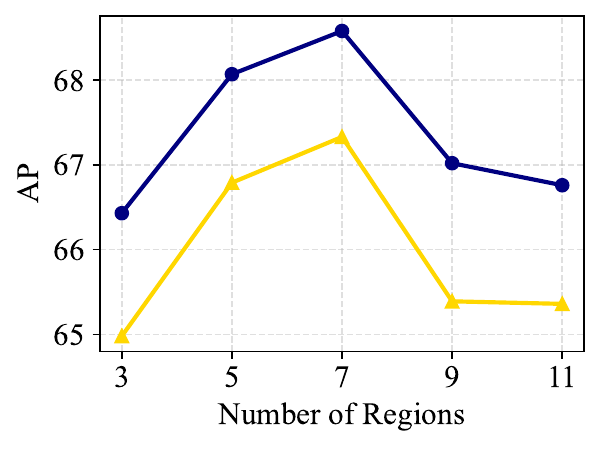}\\
\small\textbf{(b) Corner cases}
\end{minipage}
\hfill
\begin{minipage}[t]{0.24\textwidth}
\centering
\includegraphics[width=\linewidth]{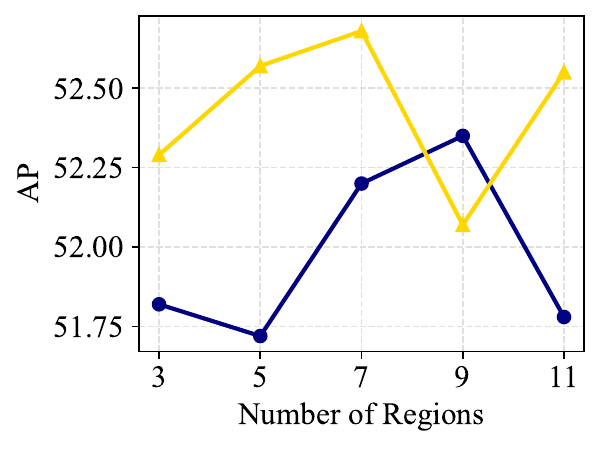}\\
\small\textbf{(c) Long-range ($>75$m)}
\end{minipage}
\hfill
\begin{minipage}[t]{0.24\textwidth}
\centering
\includegraphics[width=\linewidth]{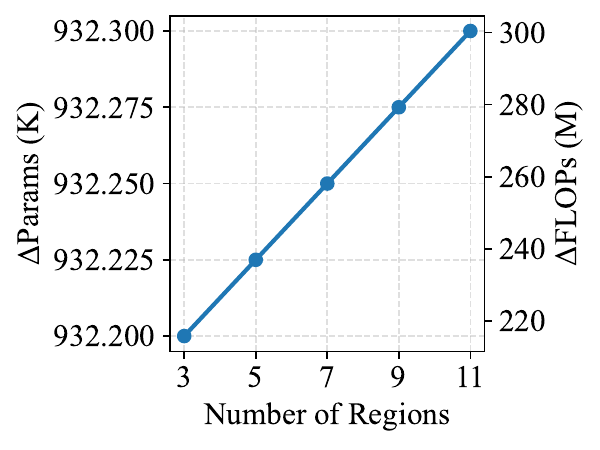}\\
\small\textbf{(d) Complexity}
\end{minipage}

\caption{
\textbf{Impact of region count on detection and efficiency.}
(a) Diverse scenes, (b) corner cases, (c) long-range detection, and (d) model complexity (Params/FLOPs).
}
\label{fig:ablation}
\end{suppdisplay}

%% file: appendix/Region_Analysis.tex
\jh{

\section{Analysis of the Learned Reliability Regions}
\label{app:region_analysis}

Table~\ref{tab:region_stats} reports what the learned region queries come to represent.
For each region we assign every BEV cell by argmax over the soft assignment weights and average the resulting statistics over the validation set; regions are ordered by mean range.
Although ARA is trained without any geometric supervision, the learned regions separate along range and observation density rather than along object locations.
Over the seven regions, the LiDAR gate correlates with mean range at a Spearman coefficient of $-0.96$ and with point density at $+0.89$.

\begin{suppdisplay}{table}
\centering
\small
\setlength{\tabcolsep}{5pt}
\renewcommand{\arraystretch}{1.08}
\caption{Physical statistics of the learned reliability regions on the aiMotive validation set, computed under the argmax region assignment. Gates are normalized by the largest region value within each modality.}
\label{tab:region_stats}
\suppfit{%
\begin{tabular*}{0.76\linewidth}{@{\extracolsep{\fill}\hspace{\tabcolsep}}lcccc}
\toprule
\textbf{Region} & \textbf{Mean range (m)} & \textbf{Point density} & \textbf{LiDAR gate} & \textbf{Camera gate} \\
\midrule
R0 & 25.3  & 12.27 & 1.00 & 1.00 \\
R5 & 31.9  & 6.76  & 0.81 & 0.85 \\
R1 & 68.1  & 9.52  & 0.95 & 0.23 \\
R4 & 83.4  & 2.43  & 0.78 & 0.28 \\
R3 & 90.1  & 2.02  & 0.31 & 0.22 \\
R2 & 92.8  & 4.17  & 0.23 & 0.37 \\
R6 & 133.0 & 0.06  & 0.00 & 0.00 \\
\bottomrule
\end{tabular*}
}
\end{suppdisplay}

The two extremes are the clearest.
R6 covers cells at a mean range of 133\,m that receive essentially no LiDAR returns (0.06 points per cell), and both gates are closed to zero: the module has learned that these cells carry no usable observation from either sensor.
R0 covers near-range cells with the highest point density and opens both gates fully.
R5 sits just beyond R0 in range and behaves similarly, with both gates high.

The intermediate regions reveal that the gates are not a single shared confidence score.
R1 lies at 68\,m with a point density close to that of R0, and its LiDAR gate remains high at 0.95, while its camera gate drops to 0.23.
This is the behavior expected of a modality-specific estimate: at this range LiDAR still returns dense measurements, whereas the projected image evidence becomes coarse.
The camera gate is high only in the two near-range regions, consistent with the loss of effective image resolution with distance, and its correlation with range ($-0.75$) is correspondingly weaker than that of the LiDAR gate.

The correspondence is not strictly monotone.
R4 and R2 lie at similar ranges, yet R4 receives a considerably higher LiDAR gate (0.78 versus 0.23) despite a lower average point density.
Mean density alone does not determine reliability---how the returns are distributed within a region matters as well---so we do not claim that the regions recover a single physical variable.
What the table supports is the weaker and more relevant claim: the latent regions organize the BEV space by how well each part of it is observed, and the gates assigned to them follow that organization separately for each modality.

}

%% file: appendix/reliability_map.tex
\newpage
\begingroup
\renewcommand{\baselinestretch}{1.13}\normalsize
\setlength{\parskip}{3pt}
\jh{

\section{Reliability Map Visualization}
\label{app:reliability_maps}

\begin{suppdisplay}{figure}
\centering
\includegraphics[width=\textwidth]{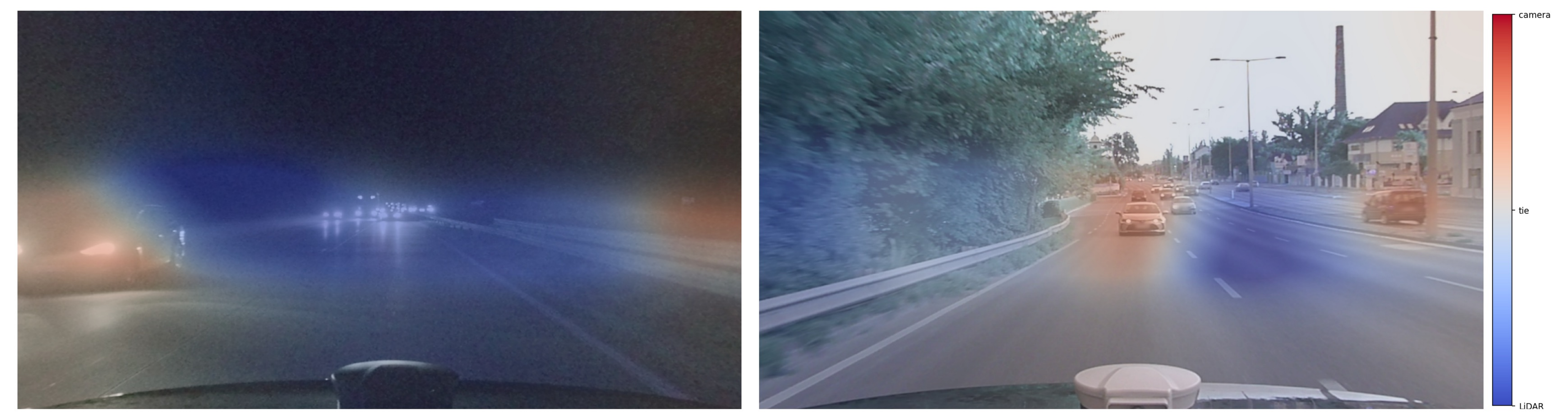}
\caption{Reliability dominance maps overlaid on the rear camera view for a night scene (left) and an urban scene (right). Red indicates locations where the camera gate exceeds the LiDAR gate, blue the opposite, and white a tie. Each map is normalized independently, so the maps should be read for their spatial structure rather than for absolute gate values.}
\label{fig:reliability_overlay}
\end{suppdisplay}

Figure~\ref{fig:reliability_overlay} visualizes which modality the gates favor at each location, projected onto the rear camera view.
The two scenes illustrate how the spatial structure of the maps follows the conditions under which each sensor is informative.

In the night scene, the map divides along illumination.
The dark road and the area around the headlights of the following vehicles are assigned to LiDAR, while the camera-favored areas are the two illuminated patches on the left, where a nearby vehicle lights the scene enough for the image to carry usable appearance information.
This is the behavior expected of a reliability signal under low illumination: the camera is trusted where the scene is lit and set aside where it is not.

In the urban scene, the map divides along image quality rather than illumination.
The vegetation along the left side is heavily motion-blurred as the vehicle passes it, and the corresponding area is assigned to LiDAR; the same holds for the far lane on the right, where objects are small and the geometry is better resolved by the point cloud.
The camera is favored along the center of the road at close range, where the image is sharp and objects occupy many pixels.

Two caveats apply when reading these maps.
First, the visualization shows the relative preference between modalities and not the absolute reliability of either, so a red region indicates only that the camera gate is the larger of the two at that location.
Second, because the gates are estimated in BEV space and projected back to the image for display, the maps are spatially smooth and should not be interpreted at the level of individual objects.

}
\endgroup

%% file: appendix/visualization.tex
\jh{
\bigskip
\section{Qualitative Visualization}
\label{app:qualitative_visualization}

Figure~\ref{fig:Qualitative} shows qualitative results in challenging rainy, night, and LiDAR-sparse scenes, involving rain spray, wiper occlusion, reduced visibility, low illumination, and sparse point observations. 
In the rainy case, BEVFusion produces inaccurate or overly large boxes, while HyperDUM still shows mislocalized predictions near wiper-occluded regions. 
In the night case, the baselines miss several vehicles in low-visibility areas, whereas DRUM detects them with better localization. 
In the LiDAR sparsity case, the baselines fail to localize distant objects under sparse point observations, while DRUM produces more accurate detections. 
Overall, DRUM produces more compact and accurate boxes under local visual and geometric degradation, suggesting that dense reliability-aware modulation suppresses unreliable features while preserving useful evidence from reliable regions. 
These results are consistent with the quantitative gains in rainy and long-range scenarios and further support the gate analysis.

\newpage
\begin{suppdisplay}{figure}
\centering
\includegraphics[
    width=\textwidth,
    height=0.44\textheight,
    keepaspectratio
]{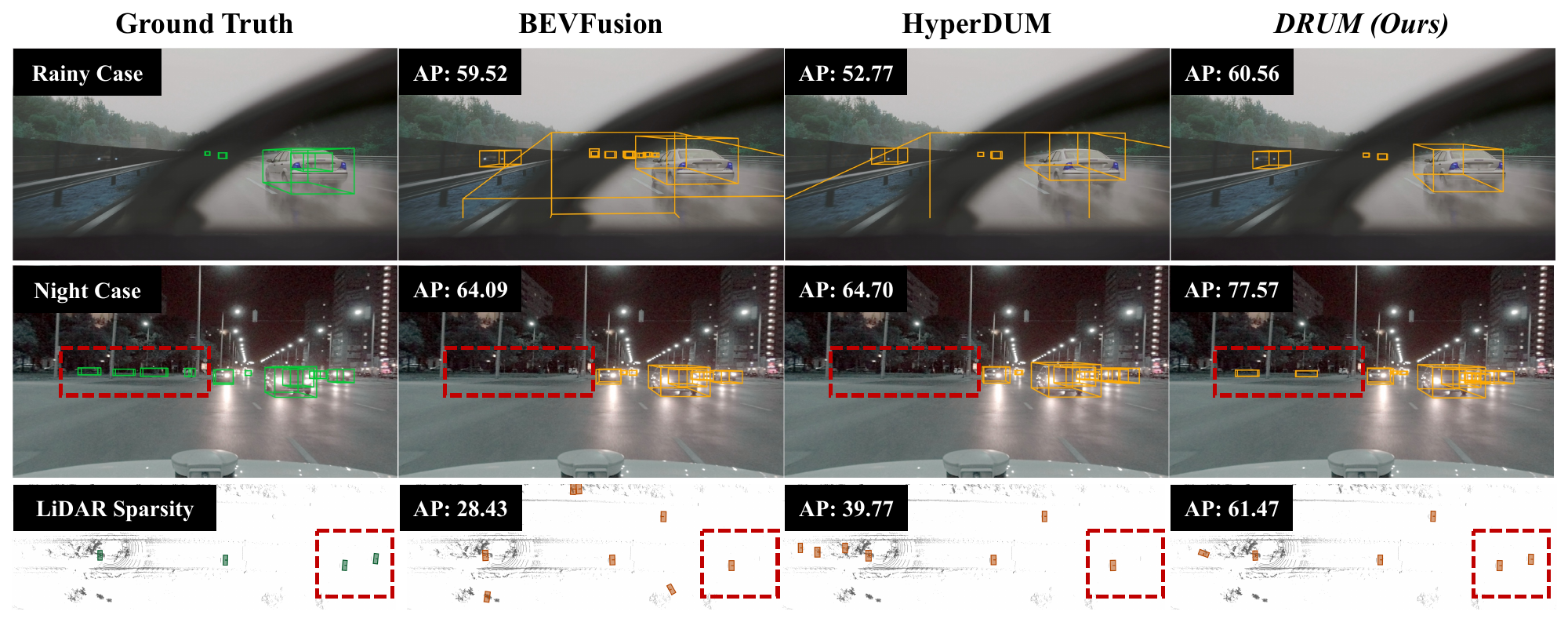}
\caption{
Qualitative comparison of 3D object detection results under challenging scenes.
}
\label{fig:Qualitative}
\end{suppdisplay}

Figure~\ref{fig:visualization} provides additional scenario-wise qualitative 3D detection results under diverse aiMotive scenarios, including highway, urban, night, and rain conditions. 
The visualized examples illustrate that DRUM can detect objects under challenging conditions such as long range, low illumination, and visually degraded regions. 
In highway and rain scenes, DRUM maintains detections for distant vehicles where object appearance becomes blurred or sparse. 
In the night scene, although camera visibility is limited, DRUM still produces reasonable detections by relying more on reliable modality evidence. 
These examples support the quantitative results in the main paper, showing that DRUM provides robust perception across heterogeneous driving environments. 
Additional video results for representative scenarios are provided in the supplementary material.

\begin{suppdisplay}{figure}
\centering
\includegraphics[
    width=\textwidth,
    height=0.44\textheight,
    keepaspectratio
]{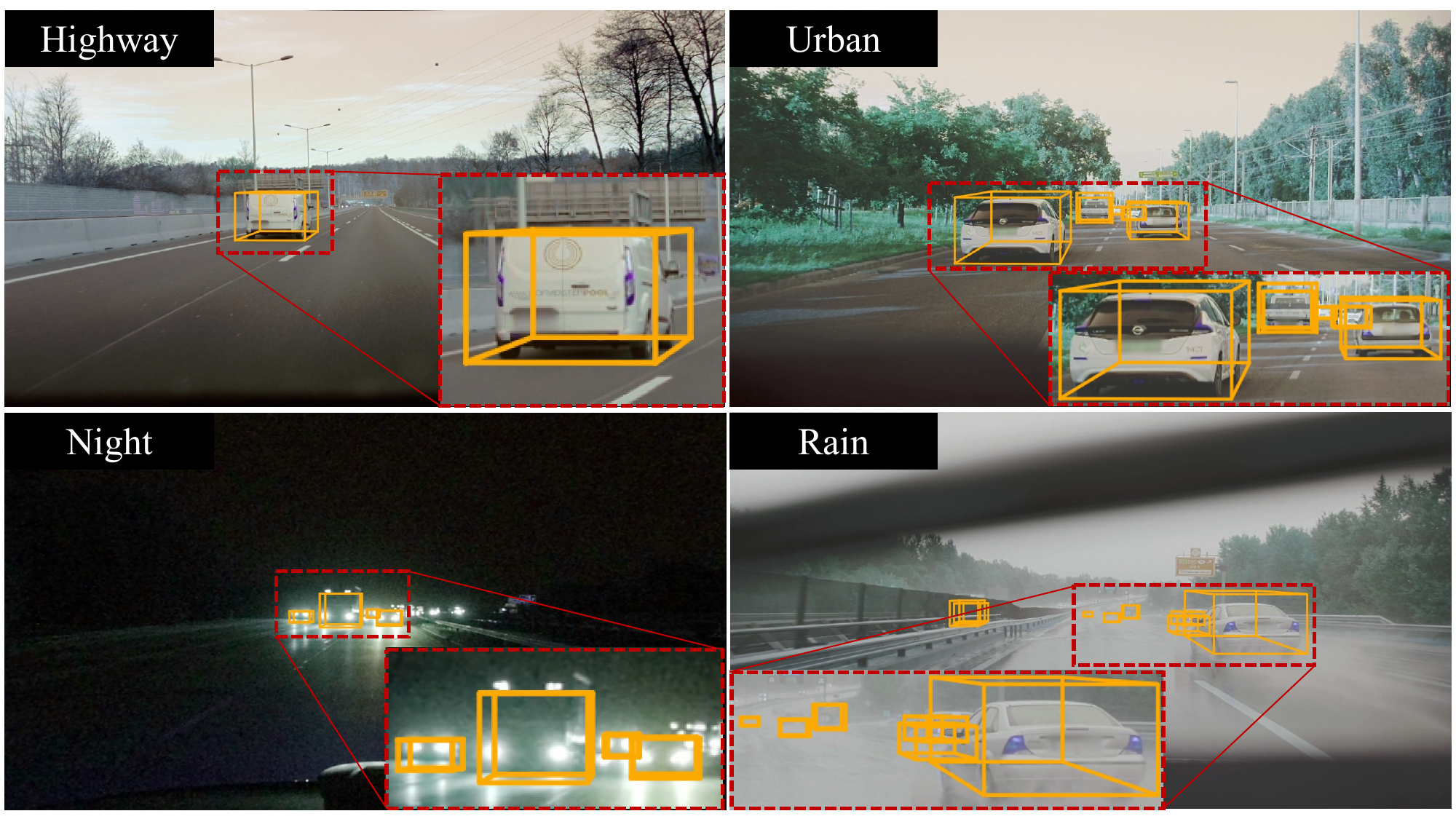}
\caption{
Qualitative visualization of 3D detection results under diverse driving scenarios.
}
\label{fig:visualization}
\end{suppdisplay}
}

\newpage
\subsection{Detection Error Analysis}
\label{app:error_analysis}
The qualitative examples above suggest that unreliable fusion mainly appears as mislocalized boxes, spurious detections, and missed objects.
To quantify these failure types, we compare DRUM with HyperDUM, the strongest uncertainty-aware baseline on aiMotive, at the level of individual detections.

\paragraph{Error types.}
Table~\ref{tab:app_error_types} counts the errors of each model on the clean validation set.
GT localization errors are ground-truth objects that are detected only with insufficient localization accuracy; duplicate false positives (FPs) are additional detections of an already matched object; localization-related FPs are false detections that overlap a ground-truth object but fail the matching criterion; and background FPs are false detections with no nearby ground-truth object.
DRUM reduces all four types, by 20--40\%.

\begin{suppdisplay}{table}
\centering
\small
\renewcommand{\arraystretch}{1.0}
\caption{Detection error counts of HyperDUM and DRUM on the clean aiMotive validation set.}
\label{tab:app_error_types}
\begin{tabular*}{0.65\linewidth}{@{\extracolsep{\fill}\hspace{\tabcolsep}}lccc}
\toprule
\textbf{Error type} & \textbf{HyperDUM} & \textbf{DRUM} & \textbf{Change} \\
\midrule
GT localization errors & 2,623 & 1,981 & $-24\%$ \\
Duplicate FPs & 771 & 461 & $-40\%$ \\
Localization-related FPs & 1,942 & 1,356 & $-30\%$ \\
Background FPs & 6,150 & 4,932 & $-20\%$ \\
\bottomrule
\end{tabular*}
\end{suppdisplay}

\paragraph{Matched ground-truth transitions.}
We further match the ground-truth objects between the two models and count, for each object, whether its detection state improves or worsens from HyperDUM to DRUM.
As shown in Table~\ref{tab:app_error_transitions}, favorable transitions outnumber unfavorable ones under clean inputs (net $+1{,}086$) and under every evaluation-time corruption.
Under Motion Blur, DRUM additionally reduces duplicate FPs by 47\%, GT localization errors by 21\%, localization-related FPs by 25\%, and background FPs by 20\%.
These counts describe detection states under a fixed matching criterion and complement, rather than replace, the AP results in the main paper.
Together with the localized degradation experiment (\cref{app:localized_degradation}), they connect the spatially selective gate response to concrete reductions in detection errors, although they do not establish that an individual gate change causes an individual recovered detection.

\begin{suppdisplay}{table}
\centering
\small
\renewcommand{\arraystretch}{1.0}
\caption{Detection-state transitions from HyperDUM to DRUM for matched ground-truth objects on aiMotive.}
\label{tab:app_error_transitions}
\begin{tabular*}{0.65\linewidth}{@{\extracolsep{\fill}\hspace{\tabcolsep}}lccc}
\toprule
\textbf{Condition} & \textbf{Favorable} & \textbf{Unfavorable} & \textbf{Net} \\
\midrule
Clean & 2,696 & 1,610 & $+1{,}086$ \\
Motion Blur & 2,692 & 1,608 & $+1{,}084$ \\
Over-Exposure & 2,565 & 1,706 & $+859$ \\
Under-Exposure & 2,418 & 1,864 & $+554$ \\
LiDAR-Fog & 2,610 & 1,774 & $+836$ \\
\bottomrule
\end{tabular*}
\end{suppdisplay}

%% file: appendix/Cost.tex
\section{Computational Cost Analysis}
\label{app:computational_cost}

\begin{suppdisplay}{table}
\centering
\small
\setlength{\tabcolsep}{4pt}
\renewcommand{\arraystretch}{1.0}

\caption{Additional computational overhead of uncertainty-aware methods on aiMotive.}
\label{tab:aiMotiveCost}

\suppfit{
\begin{tabular*}{0.65\linewidth}{@{\extracolsep{\fill}\hspace{\tabcolsep}}lcc}
\toprule
\textbf{Method} & \textbf{$\Delta$FLOPs} & \textbf{$\Delta$Params} \\
\midrule
InfMCD~\cite{supp-mi2022training} 
& 990.90M 
& \textbf{4.05K} \\
InfNoise~\cite{supp-mi2022training} 
& 990.90M 
& \textbf{4.05K} \\
LDU~\cite{supp-franchi2022latent} 
& 264.24M 
& 44.04M \\
HyperDUM~\cite{supp-chen2025hyperdimensional} 
& \textbf{111.84M} 
& 1.15M \\
\midrule
\textbf{DRUM (Ours)}
& \underline{258.08M} 
& \underline{0.93M} \\
\bottomrule
\end{tabular*}
}
\end{suppdisplay}

Table~\ref{tab:aiMotiveCost} reports the additional computational overhead of uncertainty-aware methods on aiMotive. DRUM introduces 258.08M additional FLOPs and 0.93M additional parameters, which remains moderate compared with existing uncertainty estimation approaches. In particular, stochastic methods such as InfMCD and InfNoise require repeated inference-time perturbations, whereas DRUM estimates reliability and performs reliability-aware fusion in a single forward pass. Although HyperDUM has lower FLOPs, DRUM uses fewer additional parameters and achieves stronger detection performance in our main experiments. Compared with LDU, DRUM also reduces both FLOPs and parameters while directly producing dense reliability maps for feature modulation. Overall, DRUM provides an efficient trade-off between robustness and computational cost, achieving strong performance with reasonable fusion-module overhead. The region analysis further shows that DRUM scales smoothly as the number of reliability regions increases.

%% file: appendix/Flops.tex
\newpage
\section{FLOPs Computation Protocol}
\label{app:flops_protocol}

\begingroup

We report additional computational overhead using a strict core-FLOPs counting principle. 
The purpose of this analysis is to compare the extra computation introduced by uncertainty or fusion modules, rather than to measure the full cost of each detector. 
Therefore, we count only the major operations directly introduced by the compared modules, such as linear projections, $1\times1$ convolutions, attention matrix multiplications, region assignment, region pooling, and MLPs. 
Operations shared with the backbone detector, detection heads, proposal generation, post-processing, data loading, normalization layers, and negligible element-wise operations are excluded unless otherwise specified.

We follow the same core-only counting principle for both aiMotive and nuScenes, but the reference baseline differs according to the comparison target. 
For aiMotive, we measure the additional overhead of uncertainty-aware modules inserted at the BEVFusion pre-fusion point. 
For nuScenes, we measure the additional fusion-module overhead relative to basic BEV concatenation. 
Thus, the reported FLOPs are intended for fair comparison within each table, rather than as directly interchangeable numbers across datasets.

For nuScenes, the reported values are not the full FLOPs of each complete detector. 
Instead, for each method, we extract only the component that corresponds to its fusion module and compute the additional strict core FLOPs and parameters under the same BEV fusion setting. 
This isolates the cost of the fusion mechanism itself, excluding backbone feature extraction, detection heads, proposal generation, auxiliary losses, post-processing, normalization, and other components that are not directly part of the fusion module.

Let $B$ denote the batch size, $H$ and $W$ the BEV height and width, $N=HW$ the number of BEV tokens or spatial locations, $C$ the feature dimension, $C_c$ and $C_l$ the camera and LiDAR channel dimensions, $R$ the number of reliability regions, and $D$ the projected region dimension.

\paragraph{Linear and $1\times1$ convolution.}
For a linear layer or $1\times1$ convolution with input dimension $C_{\mathrm{in}}$ and output dimension $C_{\mathrm{out}}$, we count:
\begin{equation}
F_{\mathrm{linear}}
=
B N C_{\mathrm{in}} C_{\mathrm{out}}.
\end{equation}
When bias is included, we add one operation per output element:
\begin{equation}
F_{\mathrm{linear+bias}}
=
B N C_{\mathrm{out}}(C_{\mathrm{in}}+1).
\end{equation}
A $1\times1$ convolution follows the same rule by setting $N=HW$:
\begin{equation}
F_{1\times1}
=
B H W C_{\mathrm{out}}(C_{\mathrm{in}}+1).
\end{equation}

\paragraph{General convolution.}
For a convolution with kernel size $k_h\times k_w$, input channels $C_{\mathrm{in}}$, output channels $C_{\mathrm{out}}$, output resolution $H_{\mathrm{out}}\times W_{\mathrm{out}}$, and group size $G$, we count:
\begin{equation}
F_{\mathrm{conv}}
=
B H_{\mathrm{out}} W_{\mathrm{out}} C_{\mathrm{out}}
\left(
\frac{C_{\mathrm{in}}}{G}k_h k_w
\right).
\end{equation}
With bias, this becomes:
\begin{equation}
F_{\mathrm{conv+bias}}
=
B H_{\mathrm{out}} W_{\mathrm{out}} C_{\mathrm{out}}
\left(
\frac{C_{\mathrm{in}}}{G}k_h k_w + 1
\right).
\end{equation}

\paragraph{Attention.}
For standard attention with $N$ tokens and channel dimension $C$, query, key, value, and output projections are counted as:
\begin{equation}
F_{\mathrm{proj}}
=
4BNC^2.
\end{equation}
The attention matrix computation and value aggregation are counted as:
\begin{equation}
F_{\mathrm{attn}}
=
2BN^2C.
\end{equation}
Thus, the strict attention core is:
\begin{equation}
F_{\mathrm{MHA}}
=
4BNC^2 + 2BN^2C.
\end{equation}

\paragraph{Feed-forward network.}
For a two-layer feed-forward network with hidden dimension $C_{\mathrm{mlp}}$, we count:
\begin{equation}
F_{\mathrm{FFN}}
=
BNC C_{\mathrm{mlp}} + BNC_{\mathrm{mlp}}C.
\end{equation}
If $C_{\mathrm{mlp}}=2C$, this becomes:
\begin{equation}
F_{\mathrm{FFN}}
=
4BNC^2.
\end{equation}

\subsection{aiMotive: Uncertainty-aware Module Overhead}
\label{app:flops_aimotive}

For aiMotive, we compare DRUM with uncertainty-aware baselines at the same BEVFusion pre-fusion point. 
The compared uncertainty-aware methods include InfMCD and InfNoise~\cite{supp-mi2022training}, LDU~\cite{supp-franchi2022latent}, and HyperDUM~\cite{supp-chen2025hyperdimensional}. 
Let the concatenated BEV feature be $X\in\mathbb{R}^{B\times C\times H\times W}$ and:
\begin{equation}
N_{\mathrm{elem}} = BCHW.
\end{equation}

\paragraph{Matrix multiplication.}
For a projection from $C$ to $D$, the output has $BD$ elements. 
Each output element requires $C$ multiplications and $C-1$ additions:
\begin{align}
F_{\mathrm{matmul}}
&=
BDC + BD(C-1) \\
&=
BD(2C-1) \\
&\approx
2BDC.
\end{align}

\paragraph{Einstein summation.}
For an outer-product style channel projection such as
$\mathrm{Einsum}(\text{``}BC,CD\rightarrow BCD\text{''})$, we count only multiplications:
\begin{equation}
F_{\mathrm{einsum}}
=
BCD.
\end{equation}

\paragraph{Cosine similarity.}
For cosine similarity between two vectors $u,v\in\mathbb{R}^{D}$,
\begin{equation}
\cos(u,v)
=
\frac{u^\top v}{\|u\|\|v\|}.
\end{equation}
The dot product costs:
\begin{equation}
F_{\mathrm{dot}}
=
D+(D-1)
=
2D-1.
\end{equation}
Each Euclidean norm costs:
\begin{equation}
F_{\mathrm{norm}}
=
D+(D-1)+1
=
2D.
\end{equation}
Including normalization multiplication and division, we approximate:
\begin{align}
F_{\mathrm{cos}}
&=
F_{\mathrm{dot}} + 2F_{\mathrm{norm}} + 2 \\
&=
(2D-1) + 4D + 2 \\
&=
6D+1 \\
&\approx
6D.
\end{align}

\paragraph{Entropy.}
For deterministic entropy,
\begin{equation}
H(P)
=
-\sum_i P(i)\log P(i),
\end{equation}
we approximate each element with one multiplication and one logarithm, followed by summation:
\begin{align}
F_{\mathrm{entropy}}
&=
2N_{\mathrm{elem}} + N_{\mathrm{elem}} \\
&=
3BCHW.
\end{align}
For predictive entropy and mutual information, we use the same approximation for consistency.

\paragraph{InfMCD and InfNoise.}
For stochastic uncertainty methods with $T$ stochastic feature outputs and $K$ uncertainty metrics, the additional uncertainty computation is approximated as:
\begin{equation}
F_{\mathrm{stochastic}}
=
T K F_{\mathrm{entropy}}.
\end{equation}
We note that this approximation counts the uncertainty computation over stochastic feature outputs and does not include the full detector forward cost for each stochastic pass. 
Thus, InfMCD and InfNoise follow:
\begin{equation}
F_{\mathrm{InfMCD}}
=
F_{\mathrm{InfNoise}}
=
T K \cdot 3BCHW.
\end{equation}

\paragraph{LDU.}
For LDU, uncertainty is computed by comparing the feature vector with $L$ learned prototypes using cosine similarity. 
Let $D_{\mathrm{feat}}=CHW$ be the flattened feature dimension. 
The FLOPs are:
\begin{equation}
F_{\mathrm{LDU}}
=
L F_{\mathrm{cos}}(D_{\mathrm{feat}})
\approx
6LCHW.
\end{equation}

\paragraph{HyperDUM.}
For HyperDUM, let $d$ denote the hyperdimensional projection size and $L$ the number of prototypes. 
Without channel projection, the cost consists of feature projection and prototype similarity:
\begin{equation}
F_{\mathrm{HyperDUM}}
=
F_{\mathrm{matmul}}(C,d)
+
L F_{\mathrm{cos}}(d),
\end{equation}
which is approximated as:
\begin{equation}
F_{\mathrm{HyperDUM}}
\approx
2Cd + 6Ld.
\end{equation}
With channel projection, the einsum-style channel projection and channel-level prototype similarity are included:
\begin{equation}
F_{\mathrm{HyperDUM\text{-}chan}}
=
F_{\mathrm{einsum}}(C,d)
+
L F_{\mathrm{cos}}(Cd),
\end{equation}
and therefore:
\begin{equation}
F_{\mathrm{HyperDUM\text{-}chan}}
\approx
Cd + 6LCd.
\end{equation}
This formulation captures the major projection and similarity components used for HyperDUM-style uncertainty estimation.

\paragraph{DRUM.}
For DRUM, we count only the core reliability-aware fusion operations used in our module. 
Specifically, we include region projection, soft assignment, region-wise pooling for camera and LiDAR features, and the gate MLPs. 
Following the core-only definition used in our implementation, we exclude normalization, softmax, einsum reconstruction, element-wise feature modulation, transform layers, fusion convolutions, detection heads, and all backbone operations.

Let the gating grid be $H_g\times W_g$ and:
\begin{equation}
N_g = H_gW_g.
\end{equation}
For the reported DRUM overhead, we use the same gating-grid setting as in the corresponding experiment. 
For a light variant with stride $s$, the pooled grid is:
\begin{equation}
H_g
=
\left\lfloor \frac{H-s}{s} \right\rfloor + 1,
\qquad
W_g
=
\left\lfloor \frac{W-s}{s} \right\rfloor + 1.
\end{equation}

The region projection is a $1\times1$ convolution from $C_c+C_l$ channels to $D$ channels:
\begin{equation}
F_{\mathrm{region\_proj}}
=
B N_g D(C_c+C_l+1).
\end{equation}
The soft assignment between BEV tokens and $R$ region queries is:
\begin{equation}
F_{\mathrm{assign}}
=
B N_g D R.
\end{equation}
Region-wise pooling is performed separately for camera and LiDAR features:
\begin{equation}
F_{\mathrm{pool}}^c
=
BR C_c N_g,
\qquad
F_{\mathrm{pool}}^l
=
BR C_l N_g.
\end{equation}
Thus:
\begin{equation}
F_{\mathrm{pool}}
=
BRN_g(C_c+C_l).
\end{equation}

For the gate MLP, the input dimension is:
\begin{equation}
C_{\mathrm{gate}}
=
C_c+C_l+D.
\end{equation}
With reduction ratio $\rho$, the hidden dimension is:
\begin{equation}
C_h
=
\frac{C_{\mathrm{gate}}}{\rho}.
\end{equation}
For one modality gate, where $C_m\in\{C_c,C_l\}$, the MLP cost is:
\begin{equation}
F_{\mathrm{MLP}}^{m}
=
BR
\left[
C_{\mathrm{gate}}C_h + C_h + C_hC_m + C_m
\right].
\end{equation}
For both camera and LiDAR gates:
\begin{equation}
F_{\mathrm{MLP}}
=
F_{\mathrm{MLP}}^{c}
+
F_{\mathrm{MLP}}^{l}.
\end{equation}
The total strict DRUM core FLOPs are:
\begin{equation}
F_{\mathrm{DRUM}}
=
F_{\mathrm{region\_proj}}
+
F_{\mathrm{assign}}
+
F_{\mathrm{pool}}
+
F_{\mathrm{MLP}}.
\end{equation}
The additional trainable parameters are:
\begin{equation}
P_{\mathrm{DRUM}}
=
P_{\mathrm{region\_proj}}
+
P_{\mathrm{MLP}}^{c}
+
P_{\mathrm{MLP}}^{l}.
\end{equation}

\subsection{nuScenes: Fusion-module Overhead}
\label{app:flops_nuscenes}

For nuScenes, we compare the additional overhead of representative multimodal fusion modules relative to basic BEV concatenation. 
The compared modules are derived from DeepInteraction~\cite{supp-yang2022deepinteraction}, SparseFusion~\cite{supp-xie2023sparsefusion}, and GAFusion~\cite{supp-li2024gafusion}. 
Importantly, these values are not the full FLOPs of each complete detector. 
Instead, we extract only the components that correspond to the fusion module in each method and compute their additional strict core FLOPs and parameters under the same BEV fusion setting. 
This isolates the cost of the fusion mechanism itself, excluding backbone feature extraction, detection heads, proposal generation, auxiliary losses, post-processing, normalization, and other components that are not directly part of the fusion module.

The reference baseline is basic BEV concatenation, where camera and LiDAR BEV features are concatenated without additional interaction modules. 
Thus, all reported values represent additional parameters and additional strict core FLOPs over this basic concatenation baseline.

\paragraph{SparseFusion.}
For SparseFusion, we use the component corresponding to sparse candidate fusion in Sec.~3.1 of the original paper~\cite{supp-xie2023sparsefusion}. 
Only the fusion-related sparse candidate interaction is reflected in our computation. 
Specifically, we include the candidate projector, query/key/value/output projections, self-attention among candidate tokens, and the FFN. 
We exclude candidate generation, backbone feature extraction, detection heads, proposal-level processing, and other task-specific components outside the fusion block. 
Let $N_s$ denote the number of sparse candidate tokens. 
The candidate projector is counted as:
\begin{equation}
F_{\mathrm{proj}}^{\mathrm{Sparse}}
=
BN_s C_{\mathrm{in}}C.
\end{equation}
The query/key/value/output projections are:
\begin{equation}
F_{\mathrm{qkvo}}^{\mathrm{Sparse}}
=
4BN_sC^2.
\end{equation}
The self-attention core is:
\begin{equation}
F_{\mathrm{attn}}^{\mathrm{Sparse}}
=
2BN_s^2C.
\end{equation}
The FFN cost is:
\begin{equation}
F_{\mathrm{FFN}}^{\mathrm{Sparse}}
=
BN_s C C_{\mathrm{mlp}}
+
BN_s C_{\mathrm{mlp}} C.
\end{equation}
Thus, the strict sparse candidate fusion cost is:
\begin{equation}
F_{\mathrm{SparseFusion}}
=
F_{\mathrm{proj}}^{\mathrm{Sparse}}
+
F_{\mathrm{qkvo}}^{\mathrm{Sparse}}
+
F_{\mathrm{attn}}^{\mathrm{Sparse}}
+
F_{\mathrm{FFN}}^{\mathrm{Sparse}}.
\end{equation}

\paragraph{DeepInteraction.}
For DeepInteraction, we use the component corresponding to Multi-Modal Representational Interaction in Sec.~3.1 of the original paper~\cite{supp-yang2022deepinteraction}. 
Only the fusion-related representational interaction module is reflected in our computation. 
Specifically, we include the input projection, four cross-modal attention interaction blocks, FFN integration blocks, and output projection. 
We exclude backbone feature extraction, proposal-level processing, detection heads, task losses, and other components outside the interaction module. 
The input projection is:
\begin{equation}
F_{\mathrm{proj}}^{\mathrm{DI}}
=
BNC_{\mathrm{in}}C.
\end{equation}
For four attention interaction blocks:
\begin{equation}
F_{\mathrm{attn}}^{(4)}
=
4
\left(
4BNC^2 + 2BN^2C
\right).
\end{equation}
For one FFN block:
\begin{equation}
F_{\mathrm{FFN}}
=
BNC C_{\mathrm{mlp}}
+
BNC_{\mathrm{mlp}}C.
\end{equation}
For four FFN integration blocks:
\begin{equation}
F_{\mathrm{FFN}}^{(4)}
=
4F_{\mathrm{FFN}}.
\end{equation}
The output projection is:
\begin{equation}
F_{\mathrm{out}}^{\mathrm{DI}}
=
BNC^2.
\end{equation}
Thus, the strict representational interaction cost is:
\begin{equation}
F_{\mathrm{DeepInteraction}}
=
F_{\mathrm{proj}}^{\mathrm{DI}}
+
F_{\mathrm{attn}}^{(4)}
+
F_{\mathrm{FFN}}^{(4)}
+
F_{\mathrm{out}}^{\mathrm{DI}}.
\end{equation}

\paragraph{GAFusion.}
For GAFusion, we use the component corresponding to the LiDAR-Guided Adaptive Fusion Transformer in Sec.~3.4 of the original paper~\cite{supp-li2024gafusion}. 
Only this fusion transformer block is reflected in our computation. 
Specifically, we include projection and adaptive weighting, query/key/value projections, global attention, and the MLP. 
We exclude backbone feature extraction, detection heads, auxiliary modules, task losses, and components not directly included in the fusion transformer. 
The projection and weighting term is:
\begin{equation}
F_{\mathrm{proj}}^{\mathrm{GA}}
=
BNC_{\mathrm{in}}C.
\end{equation}
The query/key/value projections are:
\begin{equation}
F_{\mathrm{qkv}}^{\mathrm{GA}}
=
3BNC^2.
\end{equation}
The global attention cost is:
\begin{equation}
F_{\mathrm{attn}}^{\mathrm{GA}}
=
2BN^2C.
\end{equation}
For an MLP with hidden dimension $C_{\mathrm{mlp}}$, the cost is:
\begin{equation}
F_{\mathrm{mlp}}^{\mathrm{GA}}
=
BNC_{\mathrm{mlp}}(2C)
+
BNC(2C_{\mathrm{mlp}}).
\end{equation}
Therefore, the strict fusion transformer cost is:
\begin{equation}
F_{\mathrm{GAFusion}}
=
F_{\mathrm{proj}}^{\mathrm{GA}}
+
F_{\mathrm{qkv}}^{\mathrm{GA}}
+
F_{\mathrm{attn}}^{\mathrm{GA}}
+
F_{\mathrm{mlp}}^{\mathrm{GA}}.
\end{equation}

\paragraph{DRUM.}
For DRUM, we count only the core reliability-aware fusion operations used in our module. 
Specifically, we include region projection, soft assignment, region-wise pooling for camera and LiDAR features, and the gate MLPs. 
Following the same core-only rule, we exclude normalization, softmax, einsum reconstruction, element-wise feature modulation, transform layers, fusion convolutions, detection heads, and all backbone operations. 
The strict core FLOPs are computed as:
\begin{equation}
F_{\mathrm{DRUM}}
=
F_{\mathrm{region\_proj}}
+
F_{\mathrm{assign}}
+
F_{\mathrm{pool}}
+
F_{\mathrm{MLP}}.
\end{equation}
The parameter count is:
\begin{equation}
P_{\mathrm{DRUM}}
=
P_{\mathrm{region\_proj}}
+
P_{\mathrm{MLP}}^{c}
+
P_{\mathrm{MLP}}^{l}.
\end{equation}
\endgroup

%% file: main.bbl
\begin{thebibliography}{50}
\providecommand{\natexlab}[1]{#1}

\bibitem[{Angelopoulos and Bates(2023)}]{angelopoulos2023conformal}
Angelopoulos, A.~N.; and Bates, S. 2023.
\newblock Conformal Prediction: A Gentle Introduction.
\newblock \emph{Foundations and Trends in Machine Learning}.

\bibitem[{Bai et~al.(2022)Bai, Hu, Zhu, Huang, Chen, Fu, and
  Tai}]{bai2022transfusion}
Bai, X.; Hu, Z.; Zhu, X.; Huang, Q.; Chen, Y.; Fu, H.; and Tai, C.-L. 2022.
\newblock {TransFusion}: Robust {LiDAR}-Camera Fusion for {3D} Object Detection
  with Transformers.
\newblock In \emph{Proc. of the IEEE/CVF Conf. on Computer Vision and Pattern
  Recognition (CVPR)}.

\bibitem[{Baumann et~al.(2024)Baumann, Baumgartner, Ghignone, K{\"u}hne,
  Fischer, Yang, Pollefeys, and Magno}]{baumann2024cr3dt}
Baumann, N.; Baumgartner, M.; Ghignone, E.; K{\"u}hne, J.; Fischer, T.; Yang,
  Y.-H.; Pollefeys, M.; and Magno, M. 2024.
\newblock {CR3DT}: Camera-{RADAR} Fusion for {3D} Detection and Tracking.
\newblock In \emph{Proc. of the IEEE/RSJ Int. Conf. on Intelligent Robots and
  Systems (IROS)}.

\bibitem[{Bijelic et~al.(2020)Bijelic, Gruber, Mannan, Kraus, Ritter,
  Dietmayer, and Heide}]{bijelic2020seeing}
Bijelic, M.; Gruber, T.; Mannan, F.; Kraus, F.; Ritter, W.; Dietmayer, K.; and
  Heide, F. 2020.
\newblock Seeing Through Fog Without Seeing Fog: Deep Multimodal Sensor Fusion
  in Unseen Adverse Weather.
\newblock In \emph{Proc. of the IEEE/CVF Conf. on Computer Vision and Pattern
  Recognition (CVPR)}.

\bibitem[{Br{\"o}dermann et~al.(2023)Br{\"o}dermann, Sakaridis, Dai, and
  Van~Gool}]{broedermann2023hrfuser}
Br{\"o}dermann, T.; Sakaridis, C.; Dai, D.; and Van~Gool, L. 2023.
\newblock {HRFuser}: A Multi-Resolution Sensor Fusion Architecture for {2D}
  Object Detection.
\newblock In \emph{Proc. of the IEEE Int. Conf. on Intelligent Transportation
  Systems (ITSC)}.

\bibitem[{Caesar et~al.(2020)Caesar, Bankiti, Lang, Vora, Liong, Xu, Krishnan,
  Pan, Baldan, and Beijbom}]{caesar2020nuscenes}
Caesar, H.; Bankiti, V.; Lang, A.~H.; Vora, S.; Liong, V.~E.; Xu, Q.; Krishnan,
  A.; Pan, Y.; Baldan, G.; and Beijbom, O. 2020.
\newblock {nuScenes}: A Multimodal Dataset for Autonomous Driving.
\newblock In \emph{Proc. of the IEEE/CVF Conf. on Computer Vision and Pattern
  Recognition (CVPR)}.

\bibitem[{Charpentier, Z{\"u}gner, and
  G{\"u}nnemann(2020)}]{charpentier2020posterior}
Charpentier, B.; Z{\"u}gner, D.; and G{\"u}nnemann, S. 2020.
\newblock Posterior Network: Uncertainty Estimation without {OOD} Samples via
  Density-Based Pseudo-Counts.
\newblock In \emph{Advances in Neural Information Processing Systems
  (NeurIPS)}.

\bibitem[{Chen et~al.(2025)Chen, Wang, Mortlock, Khargonekar, and
  Al~Faruque}]{chen2025hyperdimensional}
Chen, L.; Wang, J.; Mortlock, T.; Khargonekar, P.; and Al~Faruque, M.~A. 2025.
\newblock Hyperdimensional Uncertainty Quantification for Multimodal
  Uncertainty Fusion in Autonomous Vehicles Perception.
\newblock In \emph{Proc. of the IEEE/CVF Conf. on Computer Vision and Pattern
  Recognition (CVPR)}.

\bibitem[{Chen et~al.(2017)Chen, Ma, Wan, Li, and Xia}]{chen2017multi}
Chen, X.; Ma, H.; Wan, J.; Li, B.; and Xia, T. 2017.
\newblock Multi-View {3D} Object Detection Network for Autonomous Driving.
\newblock In \emph{Proc. of the IEEE Conf. on Computer Vision and Pattern
  Recognition (CVPR)}.

\bibitem[{Chen et~al.(2023)Chen, Zhang, Wang, Wang, and Zhao}]{chen2023futr3d}
Chen, X.; Zhang, T.; Wang, Y.; Wang, Y.; and Zhao, H. 2023.
\newblock {FUTR3D}: A Unified Sensor Fusion Framework for {3D} Detection.
\newblock In \emph{Proc. of the IEEE/CVF Conf. on Computer Vision and Pattern
  Recognition Workshops (CVPRW)}.

\bibitem[{Chen et~al.(2022)Chen, Li, Zhang, Fang, Jiang, and
  Zhao}]{chen2022autoalign}
Chen, Z.; Li, Z.; Zhang, S.; Fang, L.; Jiang, Q.; and Zhao, F. 2022.
\newblock Deformable Feature Aggregation for Dynamic Multi-Modal {3D} Object
  Detection.
\newblock In \emph{Proc. of the European Conf. on Computer Vision (ECCV)}.

\bibitem[{Cho et~al.(2025)Cho, Cao, Sun, Zhang, Pavone, Park, Yang, and
  Mao}]{cho2025cocoon}
Cho, M.; Cao, Y.; Sun, J.; Zhang, Q.; Pavone, M.; Park, J.~J.; Yang, H.; and
  Mao, Z.~M. 2025.
\newblock {Cocoon}: Robust Multi-Modal Perception with Uncertainty-Aware Sensor
  Fusion.
\newblock In \emph{Proc. of the Int. Conf. on Learning Representations (ICLR)}.

\bibitem[{Dusenberry et~al.(2020)Dusenberry, Jerfel, Wen, Ma, Snoek, Heller,
  Lakshminarayanan, and Tran}]{dusenberry2020efficient}
Dusenberry, M.~W.; Jerfel, G.; Wen, Y.; Ma, Y.-A.; Snoek, J.; Heller, K.;
  Lakshminarayanan, B.; and Tran, D. 2020.
\newblock Efficient and Scalable {Bayesian} Neural Nets with Rank-1 Factors.
\newblock In \emph{Proc. of the Int. Conf. on Machine Learning (ICML)}.

\bibitem[{Fayyad et~al.(2020)Fayyad, Jaradat, Gruyer, and
  Najjaran}]{fayyad2020deep}
Fayyad, J.; Jaradat, M.~A.; Gruyer, D.; and Najjaran, H. 2020.
\newblock Deep Learning Sensor Fusion for Autonomous Vehicle Perception and
  Localization: A Review.
\newblock \emph{Sensors}.

\bibitem[{Franchi et~al.(2022)Franchi, Yu, Bursuc, Aldea, Dubuisson, and
  Filliat}]{franchi2022latent}
Franchi, G.; Yu, X.; Bursuc, A.; Aldea, E.; Dubuisson, S.; and Filliat, D.
  2022.
\newblock Latent Discriminant Deterministic Uncertainty.
\newblock In \emph{Proc. of the European Conf. on Computer Vision (ECCV)}.

\bibitem[{Gal and Ghahramani(2016)}]{gal2016dropout}
Gal, Y.; and Ghahramani, Z. 2016.
\newblock Dropout as a {Bayesian} Approximation: Representing Model Uncertainty
  in Deep Learning.
\newblock In \emph{Proc. of the Int. Conf. on Machine Learning (ICML)}.

\bibitem[{Geiger, Lenz, and Urtasun(2012)}]{geiger2012we}
Geiger, A.; Lenz, P.; and Urtasun, R. 2012.
\newblock Are We Ready for Autonomous Driving? {The} {KITTI} Vision Benchmark
  Suite.
\newblock In \emph{Proc. of the IEEE Conf. on Computer Vision and Pattern
  Recognition (CVPR)}.

\bibitem[{Han et~al.(2022)Han, Yang, Huang, Zhang, and Yao}]{han2022multimodal}
Han, Z.; Yang, F.; Huang, J.; Zhang, C.; and Yao, J. 2022.
\newblock Multimodal Dynamics: Dynamical Fusion for Trustworthy Multimodal
  Classification.
\newblock In \emph{Proc. of the IEEE/CVF Conf. on Computer Vision and Pattern
  Recognition (CVPR)}.

\bibitem[{Hwang et~al.(2022)Hwang, Kretzschmar, Manela, Rafferty,
  Armstrong-Crews, Chen, and Anguelov}]{hwang2022cramnet}
Hwang, J.-J.; Kretzschmar, H.; Manela, J.; Rafferty, S.; Armstrong-Crews, N.;
  Chen, T.; and Anguelov, D. 2022.
\newblock {CramNet}: Camera-Radar Fusion with Ray-Constrained Cross-Attention
  for Robust {3D} Object Detection.
\newblock In \emph{Proc. of the European Conf. on Computer Vision (ECCV)}.

\bibitem[{Jia et~al.(2021)Jia, Yang, Liu, Wang, Cotofana, and
  Zhao}]{jia2020efficient}
Jia, X.; Yang, J.; Liu, R.; Wang, X.; Cotofana, S.~D.; and Zhao, W. 2021.
\newblock Efficient Computation Reduction in {Bayesian} Neural Networks through
  Feature Decomposition and Memorization.
\newblock \emph{IEEE Transactions on Neural Networks and Learning Systems
  (TNNLS)}.

\bibitem[{Jiao et~al.(2023)Jiao, Jie, Chen, Chen, Ma, and
  Jiang}]{jiao2023msmdfusion}
Jiao, Y.; Jie, Z.; Chen, S.; Chen, J.; Ma, L.; and Jiang, Y.-G. 2023.
\newblock {MSMDFusion}: Fusing {LiDAR} and Camera at Multiple Scales with
  Multi-Depth Seeds for {3D} Object Detection.
\newblock In \emph{Proc. of the IEEE/CVF Conf. on Computer Vision and Pattern
  Recognition (CVPR)}.

\bibitem[{Ku et~al.(2018)Ku, Mozifian, Lee, Harakeh, and
  Waslander}]{ku2018joint}
Ku, J.; Mozifian, M.; Lee, J.; Harakeh, A.; and Waslander, S.~L. 2018.
\newblock Joint {3D} Proposal Generation and Object Detection from View
  Aggregation.
\newblock In \emph{Proc. of the IEEE/RSJ Int. Conf. on Intelligent Robots and
  Systems (IROS)}.

\bibitem[{Lakshminarayanan, Pritzel, and
  Blundell(2017)}]{lakshminarayanan2017simple}
Lakshminarayanan, B.; Pritzel, A.; and Blundell, C. 2017.
\newblock Simple and Scalable Predictive Uncertainty Estimation using Deep
  Ensembles.
\newblock In \emph{Advances in Neural Information Processing Systems (NIPS)}.

\bibitem[{Lang et~al.(2019)Lang, Vora, Caesar, Zhou, Yang, and
  Beijbom}]{lang2019pointpillars}
Lang, A.~H.; Vora, S.; Caesar, H.; Zhou, L.; Yang, J.; and Beijbom, O. 2019.
\newblock {PointPillars}: Fast Encoders for Object Detection from Point Clouds.
\newblock In \emph{Proc. of the IEEE/CVF Conf. on Computer Vision and Pattern
  Recognition (CVPR)}.

\bibitem[{Li et~al.(2024)Li, Fan, Tian, and Fan}]{li2024gafusion}
Li, X.; Fan, B.; Tian, J.; and Fan, H. 2024.
\newblock {GAFusion}: Adaptive Fusing {LiDAR} and Camera with Multiple Guidance
  for {3D} Object Detection.
\newblock In \emph{Proc. of the IEEE/CVF Conf. on Computer Vision and Pattern
  Recognition (CVPR)}.

\bibitem[{Li et~al.(2022)Li, Chen, Qi, Li, Sun, and Jia}]{li2022unifying}
Li, Y.; Chen, Y.; Qi, X.; Li, Z.; Sun, J.; and Jia, J. 2022.
\newblock Unifying Voxel-based Representation with Transformer for {3D} Object
  Detection.
\newblock In \emph{Advances in Neural Information Processing Systems
  (NeurIPS)}.

\bibitem[{Liang et~al.(2018)Liang, Yang, Wang, and Urtasun}]{liang2018deep}
Liang, M.; Yang, B.; Wang, S.; and Urtasun, R. 2018.
\newblock Deep Continuous Fusion for Multi-Sensor {3D} Object Detection.
\newblock In \emph{Proc. of the European Conf. on Computer Vision (ECCV)}.

\bibitem[{Liang et~al.(2022)Liang, Xie, Yu, Xia, Lin, Wang, Tang, Wang, and
  Tang}]{liang2022bevfusion}
Liang, T.; Xie, H.; Yu, K.; Xia, Z.; Lin, Z.; Wang, Y.; Tang, T.; Wang, B.; and
  Tang, Z. 2022.
\newblock {BEVFusion}: A Simple and Robust {LiDAR}-Camera Fusion Framework.
\newblock In \emph{Advances in Neural Information Processing Systems
  (NeurIPS)}.

\bibitem[{Liu et~al.(2023)Liu, Tang, Amini, Yang, Mao, Rus, and
  Han}]{liu2023bevfusion}
Liu, Z.; Tang, H.; Amini, A.; Yang, X.; Mao, H.; Rus, D.~L.; and Han, S. 2023.
\newblock {BEVFusion}: Multi-Task Multi-Sensor Fusion with Unified Bird's-Eye
  View Representation.
\newblock In \emph{Proc. of the IEEE Int. Conf. on Robotics and Automation
  (ICRA)}.

\bibitem[{Malinin and Gales(2018)}]{malinin2018predictive}
Malinin, A.; and Gales, M. 2018.
\newblock Predictive Uncertainty Estimation via Prior Networks.
\newblock In \emph{Advances in Neural Information Processing Systems
  (NeurIPS)}.

\bibitem[{Matuszka et~al.(2023)Matuszka, Barton, Butykai, Hajas, Kiss,
  Kov{\'a}cs, Kuns{\'a}gi-M{\'a}t{\'e}, Lengyel, N{\'e}meth, Pet{\H{o}}, Ribli,
  Szeghy, Vajna, and Varga}]{matuszka2022aimotive}
Matuszka, T.; Barton, I.; Butykai, {\'A}.; Hajas, P.; Kiss, D.; Kov{\'a}cs, D.;
  Kuns{\'a}gi-M{\'a}t{\'e}, S.; Lengyel, P.; N{\'e}meth, G.; Pet{\H{o}}, L.;
  Ribli, D.; Szeghy, D.; Vajna, S.; and Varga, B. 2023.
\newblock {aiMotive} Dataset: A Multimodal Dataset for Robust Autonomous
  Driving with Long-Range Perception.
\newblock In \emph{ICLR 2023 Workshop on Scene Representations for Autonomous
  Driving (SR4AD)}.

\bibitem[{Mi et~al.(2022)Mi, Wang, Tian, He, and Shavit}]{mi2022training}
Mi, L.; Wang, H.; Tian, Y.; He, H.; and Shavit, N.~N. 2022.
\newblock Training-Free Uncertainty Estimation for Dense Regression:
  Sensitivity as a Surrogate.
\newblock In \emph{Proc. of the AAAI Conf. on Artificial Intelligence (AAAI)}.

\bibitem[{Mirza et~al.(2021)Mirza, Buerkle, Jarquin, Opitz, Oboril, Scholl, and
  Bischof}]{mirza2021robustness}
Mirza, M.~J.; Buerkle, C.; Jarquin, J.; Opitz, M.; Oboril, F.; Scholl, K.-U.;
  and Bischof, H. 2021.
\newblock Robustness of Object Detectors in Degrading Weather Conditions.
\newblock In \emph{Proc. of the IEEE Int. Intelligent Transportation Systems
  Conf. (ITSC)}.

\bibitem[{Ni et~al.(2023)Ni, Chen, Poduval, Zou, Mercati, and
  Imani}]{ni2023brain}
Ni, Y.; Chen, H.; Poduval, P.; Zou, Z.; Mercati, P.; and Imani, M. 2023.
\newblock Brain-Inspired Trustworthy Hyperdimensional Computing with Efficient
  Uncertainty Quantification.
\newblock In \emph{Proc. of the IEEE/ACM Int. Conf. on Computer Aided Design
  (ICCAD)}.

\bibitem[{Palladin et~al.(2024)Palladin, Dietze, Narayanan, Bijelic, and
  Heide}]{palladin2024samfusion}
Palladin, E.; Dietze, R.; Narayanan, P.; Bijelic, M.; and Heide, F. 2024.
\newblock {SAMFusion}: Sensor-Adaptive Multimodal Fusion for {3D} Object
  Detection in Adverse Weather.
\newblock In \emph{Proc. of the European Conf. on Computer Vision (ECCV)}.

\bibitem[{Philion and Fidler(2020)}]{philion2020lift}
Philion, J.; and Fidler, S. 2020.
\newblock Lift, Splat, Shoot: Encoding Images from Arbitrary Camera Rigs by
  Implicitly Unprojecting to {3D}.
\newblock In \emph{Proc. of the European Conf. on Computer Vision (ECCV)}.

\bibitem[{Postels et~al.(2022)Postels, Seg{\`u}, Sun, Sieber, Van~Gool, Yu, and
  Tombari}]{postels2021practicality}
Postels, J.; Seg{\`u}, M.; Sun, T.; Sieber, L.~D.; Van~Gool, L.; Yu, F.; and
  Tombari, F. 2022.
\newblock On the Practicality of Deterministic Epistemic Uncertainty.
\newblock In \emph{Proc. of the Int. Conf. on Machine Learning (ICML)}.

\bibitem[{Sindagi, Zhou, and Tuzel(2019)}]{sindagi2019mvx}
Sindagi, V.~A.; Zhou, Y.; and Tuzel, O. 2019.
\newblock {MVX-Net}: Multimodal {VoxelNet} for {3D} Object Detection.
\newblock In \emph{Proc. of the IEEE Int. Conf. on Robotics and Automation
  (ICRA)}.

\bibitem[{Sun et~al.(2020)Sun, Cao, Chen, and Mao}]{sun2020towards}
Sun, J.; Cao, Y.; Chen, Q.~A.; and Mao, Z.~M. 2020.
\newblock Towards Robust {LiDAR}-based Perception in Autonomous Driving:
  General Black-box Adversarial Sensor Attack and Countermeasures.
\newblock In \emph{Proc. of the USENIX Security Symposium (USENIX Security)}.

\bibitem[{Vora et~al.(2020)Vora, Lang, Helou, and
  Beijbom}]{vora2020pointpainting}
Vora, S.; Lang, A.~H.; Helou, B.; and Beijbom, O. 2020.
\newblock {PointPainting}: Sequential Fusion for {3D} Object Detection.
\newblock In \emph{Proc. of the IEEE/CVF Conf. on Computer Vision and Pattern
  Recognition (CVPR)}.

\bibitem[{Wang et~al.(2021)Wang, Ma, Zhu, and Yang}]{wang2021pointaugmenting}
Wang, C.; Ma, C.; Zhu, M.; and Yang, X. 2021.
\newblock {PointAugmenting}: Cross-Modal Augmentation for {3D} Object
  Detection.
\newblock In \emph{Proc. of the IEEE/CVF Conf. on Computer Vision and Pattern
  Recognition (CVPR)}.

\bibitem[{Wang et~al.(2023)Wang, Tang, Shi, Li, Li, Schiele, and
  Wang}]{wang2023unitr}
Wang, H.; Tang, H.; Shi, S.; Li, A.; Li, Z.; Schiele, B.; and Wang, L. 2023.
\newblock {UniTR}: A Unified and Efficient Multi-Modal Transformer for
  Bird's-Eye-View Representation.
\newblock In \emph{Proc. of the IEEE/CVF Int. Conf. on Computer Vision (ICCV)}.

\bibitem[{Wang et~al.(2024)Wang, Caesar, Nan, and Kooij}]{wang2024unibev}
Wang, S.; Caesar, H.; Nan, L.; and Kooij, J. F.~P. 2024.
\newblock {UniBEV}: Multi-Modal {3D} Object Detection with Uniform {BEV}
  Encoders for Robustness against Missing Sensor Modalities.
\newblock In \emph{Proc. of the IEEE Intelligent Vehicles Symposium (IV)}.

\bibitem[{Xie et~al.(2023)Xie, Xu, Rakotosaona, Rim, Tombari, Keutzer,
  Tomizuka, and Zhan}]{xie2023sparsefusion}
Xie, Y.; Xu, C.; Rakotosaona, M.-J.; Rim, P.; Tombari, F.; Keutzer, K.;
  Tomizuka, M.; and Zhan, W. 2023.
\newblock {SparseFusion}: Fusing Multi-Modal Sparse Representations for
  Multi-Sensor {3D} Object Detection.
\newblock In \emph{Proc. of the IEEE/CVF Int. Conf. on Computer Vision (ICCV)}.

\bibitem[{Yan et~al.(2023)Yan, Liu, Sun, Jia, Li, Wang, and
  Zhang}]{yan2023cross}
Yan, J.; Liu, Y.; Sun, J.; Jia, F.; Li, S.; Wang, T.; and Zhang, X. 2023.
\newblock Cross Modal Transformer: Towards Fast and Robust {3D} Object
  Detection.
\newblock In \emph{Proc. of the IEEE/CVF Int. Conf. on Computer Vision (ICCV)}.

\bibitem[{Yang et~al.(2022)Yang, Chen, Miao, Li, Zhu, and
  Zhang}]{yang2022deepinteraction}
Yang, Z.; Chen, J.; Miao, Z.; Li, W.; Zhu, X.; and Zhang, L. 2022.
\newblock {DeepInteraction}: {3D} Object Detection via Modality Interaction.
\newblock In \emph{Advances in Neural Information Processing Systems
  (NeurIPS)}.

\bibitem[{Yeong et~al.(2021)Yeong, Velasco-Hernandez, Barry, and
  Walsh}]{yeong2021sensor}
Yeong, D.~J.; Velasco-Hernandez, G.; Barry, J.; and Walsh, J. 2021.
\newblock Sensor and Sensor Fusion Technology in Autonomous Vehicles: A Review.
\newblock \emph{Sensors}.

\bibitem[{Yin, Zhou, and Kr{\"a}henb{\"u}hl(2021)}]{yin2021multimodal}
Yin, T.; Zhou, X.; and Kr{\"a}henb{\"u}hl, P. 2021.
\newblock Multimodal Virtual Point {3D} Detection.
\newblock In \emph{Advances in Neural Information Processing Systems
  (NeurIPS)}.

\bibitem[{Yoo et~al.(2020)Yoo, Kim, Kim, and Choi}]{yoo20203d}
Yoo, J.~H.; Kim, Y.; Kim, J.; and Choi, J.~W. 2020.
\newblock {3D-CVF}: Generating Joint Camera and {LiDAR} Features Using
  Cross-View Spatial Feature Fusion for {3D} Object Detection.
\newblock In \emph{Proc. of the European Conf. on Computer Vision (ECCV)}.

\bibitem[{Zhou and Tuzel(2018)}]{zhou2018voxelnet}
Zhou, Y.; and Tuzel, O. 2018.
\newblock {VoxelNet}: End-to-End Learning for Point Cloud Based {3D} Object
  Detection.
\newblock In \emph{Proc. of the IEEE/CVF Conf. on Computer Vision and Pattern
  Recognition (CVPR)}.

\end{thebibliography}

\begin{thebibliography}{11}
\providecommand{\natexlab}[1]{#1}

\bibitem[{Chen et~al.(2025)Chen, Wang, Mortlock, Khargonekar, and
  Al~Faruque}]{supp-chen2025hyperdimensional}
Chen, L.; Wang, J.; Mortlock, T.; Khargonekar, P.; and Al~Faruque, M.~A. 2025.
\newblock Hyperdimensional Uncertainty Quantification for Multimodal
  Uncertainty Fusion in Autonomous Vehicles Perception.
\newblock In \emph{Proc. of the IEEE/CVF Conf. on Computer Vision and Pattern
  Recognition (CVPR)}.

\bibitem[{Cho et~al.(2025)Cho, Cao, Sun, Zhang, Pavone, Park, Yang, and
  Mao}]{supp-cho2025cocoon}
Cho, M.; Cao, Y.; Sun, J.; Zhang, Q.; Pavone, M.; Park, J.~J.; Yang, H.; and
  Mao, Z.~M. 2025.
\newblock {Cocoon}: Robust Multi-Modal Perception with Uncertainty-Aware Sensor
  Fusion.
\newblock In \emph{Proc. of the Int. Conf. on Learning Representations (ICLR)}.

\bibitem[{Franchi et~al.(2022)Franchi, Yu, Bursuc, Aldea, Dubuisson, and
  Filliat}]{supp-franchi2022latent}
Franchi, G.; Yu, X.; Bursuc, A.; Aldea, E.; Dubuisson, S.; and Filliat, D.
  2022.
\newblock Latent Discriminant Deterministic Uncertainty.
\newblock In \emph{Proc. of the European Conf. on Computer Vision (ECCV)}.

\bibitem[{Li et~al.(2024)Li, Fan, Tian, and Fan}]{supp-li2024gafusion}
Li, X.; Fan, B.; Tian, J.; and Fan, H. 2024.
\newblock {GAFusion}: Adaptive Fusing {LiDAR} and Camera with Multiple Guidance
  for {3D} Object Detection.
\newblock In \emph{Proc. of the IEEE/CVF Conf. on Computer Vision and Pattern
  Recognition (CVPR)}.

\bibitem[{Liu et~al.(2021)Liu, Lin, Cao, Hu, Wei, Zhang, Lin, and
  Guo}]{supp-liu2021swin}
Liu, Z.; Lin, Y.; Cao, Y.; Hu, H.; Wei, Y.; Zhang, Z.; Lin, S.; and Guo, B.
  2021.
\newblock {Swin Transformer}: Hierarchical Vision Transformer using Shifted
  Windows.
\newblock In \emph{Proc. of the IEEE/CVF Int. Conf. on Computer Vision (ICCV)}.

\bibitem[{Liu et~al.(2023)Liu, Tang, Amini, Yang, Mao, Rus, and
  Han}]{supp-liu2023bevfusion}
Liu, Z.; Tang, H.; Amini, A.; Yang, X.; Mao, H.; Rus, D.~L.; and Han, S. 2023.
\newblock {BEVFusion}: Multi-Task Multi-Sensor Fusion with Unified Bird's-Eye
  View Representation.
\newblock In \emph{Proc. of the IEEE Int. Conf. on Robotics and Automation
  (ICRA)}.

\bibitem[{Mi et~al.(2022)Mi, Wang, Tian, He, and Shavit}]{supp-mi2022training}
Mi, L.; Wang, H.; Tian, Y.; He, H.; and Shavit, N.~N. 2022.
\newblock Training-Free Uncertainty Estimation for Dense Regression:
  Sensitivity as a Surrogate.
\newblock In \emph{Proc. of the AAAI Conf. on Artificial Intelligence (AAAI)}.

\bibitem[{{MMDetection3D Contributors}(2020)}]{supp-mmdet3d2020}
{MMDetection3D Contributors}. 2020.
\newblock {MMDetection3D}: {OpenMMLab} Next-Generation Platform for General
  {3D} Object Detection.

\bibitem[{Xie et~al.(2023)Xie, Xu, Rakotosaona, Rim, Tombari, Keutzer,
  Tomizuka, and Zhan}]{supp-xie2023sparsefusion}
Xie, Y.; Xu, C.; Rakotosaona, M.-J.; Rim, P.; Tombari, F.; Keutzer, K.;
  Tomizuka, M.; and Zhan, W. 2023.
\newblock {SparseFusion}: Fusing Multi-Modal Sparse Representations for
  Multi-Sensor {3D} Object Detection.
\newblock In \emph{Proc. of the IEEE/CVF Int. Conf. on Computer Vision (ICCV)}.

\bibitem[{Yang et~al.(2022)Yang, Chen, Miao, Li, Zhu, and
  Zhang}]{supp-yang2022deepinteraction}
Yang, Z.; Chen, J.; Miao, Z.; Li, W.; Zhu, X.; and Zhang, L. 2022.
\newblock {DeepInteraction}: {3D} Object Detection via Modality Interaction.
\newblock In \emph{Advances in Neural Information Processing Systems
  (NeurIPS)}.

\bibitem[{Zhou and Tuzel(2018)}]{supp-zhou2018voxelnet}
Zhou, Y.; and Tuzel, O. 2018.
\newblock {VoxelNet}: End-to-End Learning for Point Cloud Based {3D} Object
  Detection.
\newblock In \emph{Proc. of the IEEE/CVF Conf. on Computer Vision and Pattern
  Recognition (CVPR)}.

\end{thebibliography}
